\documentclass{article}

\PassOptionsToPackage{numbers}{natbib}
\usepackage[main, final]{neurips_2026}

\usepackage[utf8]{inputenc}   
\usepackage[T1]{fontenc}      
\usepackage{hyperref}         
\usepackage{url}              
\usepackage{booktabs}         
\usepackage{amsfonts}         
\usepackage{nicefrac}         
\usepackage{microtype}        
\usepackage[dvipsnames]{xcolor}           
\usepackage{amsmath,amssymb}
\usepackage{graphicx}
\usepackage{multirow}
\usepackage{subcaption}
\usepackage{xspace}
\usepackage{enumitem}
\usepackage{wrapfig}
\usepackage{tikz}
\usepackage{adjustbox}
\usepackage{siunitx, colortbl}
\usepackage{listings}
\usepackage[normalem]{ulem}
\usetikzlibrary{positioning, arrows.meta, calc, fit, backgrounds}
\usepackage[capitalize]{cleveref}
\crefname{section}{Sec.}{Secs.}
\Crefname{section}{Section}{Sections}
\crefname{table}{Tab.}{Tabs.}
\Crefname{table}{Table}{Tables}

\usepackage{algorithm}
\usepackage{algorithmic}
\usepackage{needspace}

\newcommand{\ie}{\textit{i.e.}\xspace}
\newcommand{\eg}{\textit{e.g.}\xspace}

\newcommand{\stcfg}{\mbox{\textsc{cw-cfg}}\xspace}
\newcommand{\ttg}{\mbox{\textsc{v-ttg}}\xspace}
\newcommand{\our}{HalluciText\xspace}
\newcommand{\Hquad}{\hspace{0.5em}}
\newcommand{\rev}[1]{{\color{black}#1}}
\newcommand{\zt}{z_t}
\newcommand{\ztm}{z_{t-1}}
\newcommand{\zpred}{\hat{z}_0}
\newcommand{\zref}{z_0^{\text{ref}}}
\newcommand{\epscond}{\epsilon^{\text{cond}}}
\newcommand{\epsuncond}{\epsilon^{\text{uncond}}}
\newcommand{\smap}{S(x,y)}

\renewcommand{\hat}[1]{\widehat{#1}}

\title{HalluciText: Mitigating Text Hallucinations \\ in Diffusion-Based Image Restoration}

\author{%
\textbf{Zhiming Hu}$^{1}$ \quad \textbf{Angela Ye}$^{1}$\thanks{Equal contribution. \quad \textsuperscript{\dag}Equal advising.} \quad \textbf{Ran Zhang}$^{1*}$ \quad \textbf{Tristan Ty Aumentado-Armstrong}$^1$ \\\quad \textbf{Samrudhdhi B. Rangrej}$^1$ \quad
\textbf{Faraz Ali}$^1$ \quad \textbf{Dong Huo}$^1$\\ \quad \textbf{Konstantinos Derpanis}$^{1,2,3,4}$ \quad \textbf{Alex Levinshtein}\textsuperscript{1\dag} \quad \textbf{Iqbal Mohomed}\textsuperscript{1\dag}\\
$^1$AIC-Toronto, Samsung Electronics \Hquad $^2$University of Toronto \Hquad $^3$Vector Institute \Hquad $^4$York University \\
\texttt{\{zhiming.hu, angela.ye, ran.zhang\}@samsung.com}\\[0.4em]
{\hypersetup{pdfborder={0 0 0}}\href{https://hallucitext.github.io/}{\textcolor{magenta}{\texttt{https://hallucitext.github.io/}}}}
}

\begin{document}

\maketitle

\begin{abstract}

Diffusion-based image restoration models produce visually compelling results but systematically hallucinate text\rev{,} generating characters that appear sharp and legible yet are factually incorrect.
As text fidelity emerges as a key requirement for real-world image restoration, this failure mode poses a fundamental barrier to wide deployments of diffusion-based models: 
a model that replaces degraded-but-faithful text with sharp-but-wrong text misleads users and erodes trust. 
Recent text-aware models mitigate this by feeding text extracted from intermediate outputs or low-resolution (LR) images into the prompt,
but they provide no mechanism to detect or correct the hallucinations that still commonly arise. 
In this work, we present a systematic study on how to improve text restoration during denoising, demonstrating that standard global conditioning alone is inadequate and that optical character recognition (OCR) confidence scores reliably predict word-level correctness.
Grounded in these findings, we propose \our, a training-free framework consisting of two complementary interventions:
(i) Confidence-Weighted Classifier-Free Guidance (\stcfg), which concentrates guidance energy on text regions weighted by OCR confidence to improve text recall; and
(ii) VLM-Guided Test-Time Guidance (\ttg), which leverages a vision-language model (VLM) to identify hallucinated regions and corrects them 
towards a faithful reference, improving text precision.
Both operate solely on the noise prediction or latent representation, making them agnostic to the diffusion backbone and text spotting model.
We demonstrate the effectiveness of \our on state-of-the-art (SOTA) text-aware models, achieving up to 4.42 points of improvement in end-to-end text recognition F1 on several datasets without degrading image quality.
\end{abstract}

\section{Introduction}
\label{sec:introduction}

\begin{figure}[t]
    \centering
    \includegraphics[width=1.0\textwidth]{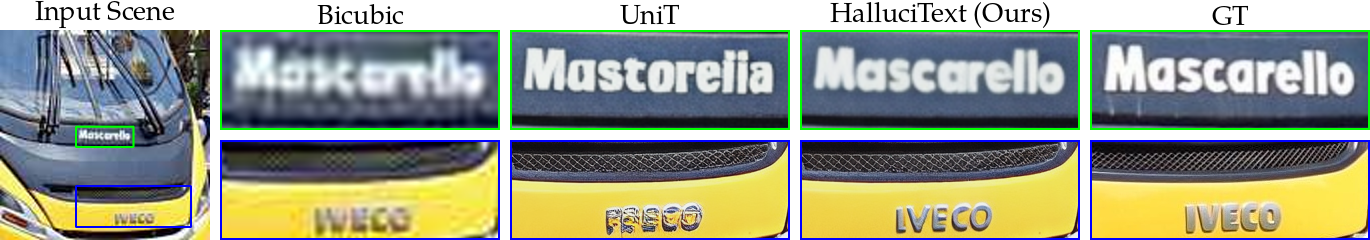}
    \includegraphics[width=1.0\textwidth]{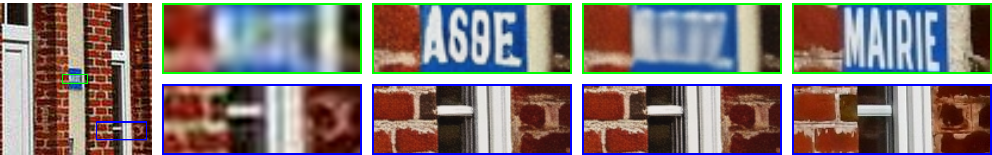}
    \caption{
    Comparing
    our \our and UniT~\cite{kim2025unified}. 
    Our method 
    faithfully restores
    all forms of text hallucination\rev{,} accurately recovering partially (``Mascarello'') or entirely (``IVECO'') corrupted text when low-resolution evidence is sufficient, while withholding erroneous generation where evidence is weak (``MAIRIE''). This selective approach yields superior restoration quality and fidelity, all without compromising high-resolution detail in background regions, as seen in the brick textures.
    }
    \vspace{-4pt}
    \label{fig:teaser}
\end{figure}

Diffusion models have emerged as the dominant paradigm for image restoration, achieving state-of-the-art perceptual quality on super-resolution (SR)~\cite{wang2024exploiting,lin2024diffbir,sun2024pisasr}, deblurring~\cite{wu2024id, ren2023multiscale}, and general degradation removal~\cite{lin2024diffbir, yu2024scaling}.
Methods such as StableSR~\cite{wang2024exploiting}, DiffBIR~\cite{lin2024diffbir}, PiSA-SR~\cite{sun2024pisasr}, SUPIR~\cite{yu2024scaling}, and the recent text-aware models TeReDiff~\cite{min2025tair} and UniT~\cite{kim2025unified} produce images that are visually compelling to humans. %
However, a critical and under-explored failure mode undermines their reliability: \emph{text hallucination}.

Text hallucinations in diffusion-based SR manifest in various ways. Some confuse visually similar characters (\eg, ``a'' vs.\ ``o'' or ``i'' vs.\ ``l''), as in the UniT output for ``Mascarello'' (see \cref{fig:teaser}). Others deviate entirely from text to form blobs of sharp textures (``IVECO'' in \cref{fig:teaser}) or can be purely imagined glyphs, with no low-resolution evidential support
(``MAIRIE'' in \cref{fig:teaser}).
As generative SR moves toward real-world deployment on mobile devices and camera apps~\cite{min2025tair,kim2025unified}, text fidelity becomes critical: %
users reading digital signage, receipts, or documents through a camera app must be able to trust that the restored text is correct.
A model that replaces degraded characters with confident hallucinations does not merely fail silently\rev{;} it actively misleads users and erodes trust.

Despite its practical importance, text hallucination in diffusion restoration has received little systematic study. Recent text-aware models~\cite{kim2025unified, min2025tair} incorporate text spotting modules that recognize text at intermediate denoising steps and feed the predictions back as conditioning. However, these methods have two key limitations. First, the recognized text is aggregated into a \emph{global} conditioning signal \rev{(}a single prompt or embedding that guides the entire image uniformly\rev{),} rather than targeting text regions specifically, and have no regard for the quality and reliability of the recognition. %
Second, they provide no explicit mechanism to \emph{detect} or \emph{correct} hallucinations that still arise: if the model generates a sharp but incorrect word, nothing in the pipeline identifies or repairs it.

To address these limitations, we first conduct a systematic study of text
hallucinations on a held-out validation set (see \cref{sec:analysis}), revealing three key findings: 
(i) even with \textit{ground-truth} text as the conditioning prompt, the model still fails to restore a substantial fraction of words correctly, showing that hallucinations arise from the generative dynamics themselves and not just from conditioning quality; 
(ii) OCR confidence scores are fairly well-calibrated predictors of
word-level correctness, and explicitly concentrating guidance energy on text regions helps to restore more text correctly; and 
(iii) even after spatially-guided denoising, a
large fraction of words remain hallucinated \rev{(}sharp and confident yet incorrect\rev{),} motivating a
complementary test-time correction step.

Grounded in these findings, we propose \our, a training-free framework consisting of two complementary interventions.
\textit{Confidence-Weighted Classifier-Free Guidance (\stcfg)} replaces the scalar CFG scale with a spatially varying guidance map weighted by OCR confidence, concentrating guidance energy in text regions throughout denoising to improve text \emph{recall}.
Because it operates directly on the noise prediction output rather than on internal attention maps, \stcfg is agnostic to the backbone architecture.
\textit{VLM-Guided Test-Time Guidance (\ttg)} addresses the complementary failure mode: at certain designated denoising steps, it queries a vision-language model (VLM) to identify hallucinated text regions and applies gradient-based latent correction toward a faithful regression-based reference (\ie, SwinIR~\cite{liang2021swinir}), selectively replacing sharp-but-wrong content with structurally faithful character structure to improve text \emph{precision} with minimal recall cost. 

\stcfg and \ttg are complementary: \stcfg addresses insufficient text focus (a guidance-phase intervention on noise predictions), while \ttg addresses wrong text generation (a correction-phase intervention on latents).
They occupy different stages of the denoising pipeline, do not interfere with each other, and jointly improve both precision and recall.
\rev{Crucially, both are inference-time techniques and do not require retraining or architectural modifications.}

\needspace{4\baselineskip}
Our contributions are:
\begin{itemize}[leftmargin=*,itemsep=2pt,label=\textbullet]
 \item The first systematic analysis of diffusion-based text hallucination dynamics, identifying the limitations of standard CFG
 and validating OCR confidence as a reliable predictor of correctness.
 \item We propose two complementary test-time mechanisms: \stcfg, which leverages spatially-targeted, confidence-weighted guidance to improve text recall, and \ttg, which employs VLM-guided latent correction to boost text precision by selectively rectifying hallucinated regions.

 \item Extensive experiments against state-of-the-art diffusion-based image restoration models demonstrate that \our significantly enhances text restoration performance, improving the OCR F1 score by 4.42 points while maintaining comparable perceptual quality.
\end{itemize}

\section{Related Work}
\label{sec:related_work}

\paragraph{Diffusion-based image restoration.}
Diffusion models have achieved remarkable success in image restoration by leveraging learned priors from large-scale pretraining.
StableSR~\cite{wang2024exploiting} employs a time-aware encoder to condition Stable Diffusion for super-resolution.
DiffBIR~\cite{lin2024diffbir} adopts a two-stage pipeline combining a regression-based preprocessor with a diffusion-based refinement module.
SUPIR~\cite{yu2024scaling} scales up restoration quality by conditioning on LLM-generated captions.
PiSA-SR~\cite{sun2024pisasr} decouples pixel-level fidelity and semantic-level detail into dual LoRA modules for adjustable super-resolution.
While these methods produce visually compelling outputs, none explicitly addresses text fidelity, and all are susceptible to text hallucination.
TeReDiff~\cite{min2025tair} introduced an early text-aware diffusion restoration framework, which incorporates a text spotting module (TSM) to extract text from intermediate diffusion outputs for use as prompts. UniT~\cite{kim2025unified} extends this methodology by adopting a diffusion transformer (DiT) backbone~\cite{peebles2023scalable} and leveraging a VLM to refine the TSM outputs before they are utilized as prompts.
Our work is complementary to these text-aware architectures: rather than proposing a new restoration model, we study the hallucination phenomenon itself and propose training-free inference-time solutions that generalize across architectures.

\paragraph{Spatially-aware guidance in diffusion models.}
Classifier-free guidance (CFG)~\cite{ho2022cfg} has become the standard mechanism for
text-based control
in diffusion models, but applies a uniform scalar scale across the image.
Several works have explored spatially varying guidance.
Attend-and-Excite~\cite{chefer2023attend} optimizes cross-attention maps to ensure all prompt tokens receive sufficient attention.
SynGen~\cite{rassin2024linguistic} introduces spatially-aware attention guidance for compositional generation with correct attribute binding.
S-CFG~\cite{shen2024rethinking} observes that a global CFG scale produces spatial inconsistency across semantically distinct regions and 
proposes partitioning the latent into semantic segments, 
each receiving customized guidance derived from attention maps.
While S-CFG targets text-to-image generation and defines regions purely from attention statistics, our \stcfg is designed for restoration and derives its spatial map from OCR confidences, directly targeting the text fidelity objective.
Most related to our approach, SRSR~\cite{chen2025srsr} proposes spatially targeted CFG (STCFG), which selectively disables CFG in ungrounded regions\rev{,} pixels not associated with any semantic tag\rev{,} to prevent stray text-conditioning leakage from global tokens, such as punctuation. \rev{Our \stcfg instead conditions the guidance weight on a measured reliability estimate of the conditioning content itself, the per-word OCR confidence, and recomputes it from the current intermediate output, so the map is continuous, per-instance, and changes as denoising proceeds.}

\paragraph{Test-time optimization in diffusion models.}
Gradient-based guidance has been applied to diffusion models since early work on classifier guidance \cite{dhariwal2021diffusion, li2026test}.
For inverse problems (\eg, inpainting and super-resolution), such methods \cite{daras2024survey,chung2025diffusion,kawar2022denoising,chung2023diffusion} guide the denoising trajectory toward consistency with an observation.
Others~\cite{yu2023freedom,bansal2023universal,ye2024tfg,song2023loss} consider more general guidance problems, via flexible energy functions.
\rev{Generic test-time guidance optimizes a fixed energy, typically observation consistency, over
the whole image and throughout sampling.} Our \ttg differs in that it uses a 
VLM %
as a \emph{semantic} quality judge to identify which specific regions require correction, then applies spatially-masked guidance toward a faithful reference.
This selective, semantics-driven approach avoids unnecessarily modifying well-restored regions.

\section{Analysis of Text Hallucination in Diffusion Restoration}
\label{sec:analysis}

We begin with a systematic analysis to understand the nature of text hallucinations in diffusion-based
restoration and to ground our method design in empirical observations.

\begin{figure*}[htbp]
    \begin{subfigure}[b]{0.27\textwidth}%
        \vspace{0pt}
        \centering
        {
\setlength{\tabcolsep}{1.9pt} %
\raisebox{0.35in}{%
\begin{adjustbox}{max width=\linewidth}
        \vspace{-0.54in}
    \begin{tabular}{@{}lccc@{}}
    \toprule
       & \multicolumn{3}{c}{Text Recognition}\\
      \cmidrule{2-4} 
       & OCR-P$\uparrow$ & OCR-R$\uparrow$ & OCR-F1$\uparrow$  \\ \midrule %
      Qwen2.5-7B & 0.55 & 0.32 & 0.40 \\
      Qwen3-8B & 0.58 & 0.33 & 0.42 \\
      Gemma4-31B & 0.58 & 0.35 & 0.43 \\
      GT text & 0.60 & 0.36 & 0.45 \\
      \bottomrule   
    \end{tabular}
    \end{adjustbox}
    }
}
    
        \caption{GT vs.~Extracted Prompts}
        \label{fig:table}
    \end{subfigure}
    \centering
    \hfill
    \begin{subfigure}[b]{0.35\textwidth}
        \vspace{0pt}    
        \centering
        \includegraphics[width=\textwidth]{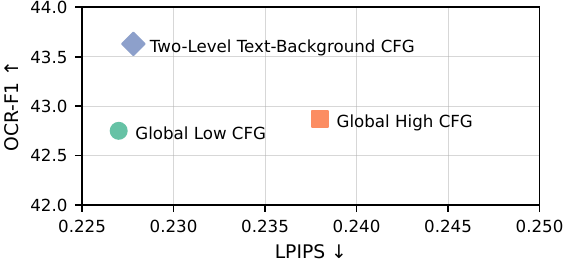}
        \caption{OCR-F1 vs.\ LPIPS tradeoff}
        \label{fig:ocr_lpips}
    \end{subfigure}
    \hfill
    \begin{subfigure}[b]{0.35\textwidth}
        \vspace{0pt}
        \centering
        \includegraphics[width=\textwidth]{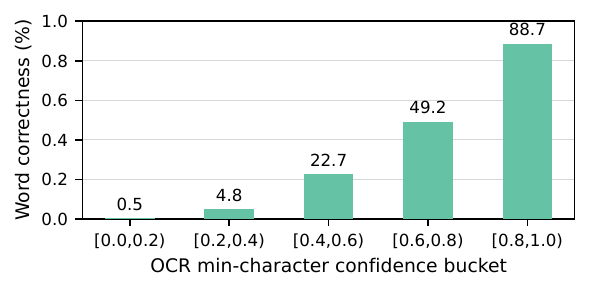}
        \caption{Confidence predicts correctness}        
        \label{fig:confidence}
    \end{subfigure}
    \caption{ Motivation for \stcfg.
    (a) Though stronger VLMs with UniT consistently improve results, even using ground-truth (GT) text remains suboptimal.
    (b) Low global guidance under-recovers text, but increasing it degrades image fidelity. 
    However, a simple non-uniform CFG (high on text and low elsewhere) achieves a superior tradeoff.
    (c) Text instances with higher word-level OCR confidence are more likely to match the GT, naturally suggesting confidence-weighted guidance.
    }
    \label{fig:diagnostic}
\end{figure*}

\subsection{Experimental Setup}
\label{sec:analysis_setup}

All analysis experiments are conducted with the UniT model~\cite{kim2025unified}, a SOTA text-aware SR model, on a held-out validation set constructed following the data curation pipeline of TeReDiff~\cite{min2025tair}, keeping the SA-Text\rev{-Test} and Real-Text test sets strictly blind for final evaluation. The validation set consists of 1,000 images under Level-2 RealESRGAN degradation~\cite{min2025tair, jie2022DASR}, with dense ground-truth text annotations.
At each timestep $t$, 
the built-in TSM outputs the detected text polygons $\{P_j\}$, recognized text strings, and per-character confidence scores.
Specifically, the UniT model employs Qwen2.5-VL-7B-Instruct~\cite{bai2025qwen2} as the model to extract the initial prompt from the low-resolution (LR) image. 
We define the minimum per-character confidence for word $j$ as $c_j = \min_k \text{conf}(k)$, where $k$ indexes characters within the recognized word and $\text{conf}(k)$ is the recognition confidence score for that character.

\subsection{Text Conditioning Alone Cannot Eliminate Hallucinations}
\label{sec:finding1}
\cref{fig:table} summarizes text quality metric results for UniT~\cite{kim2025unified} using various prompt extraction models. It is obtained by applying off-the-shelf text spotting models (\ie, TESTR~\cite{Zhang_2022_CVPR}) to restoration outputs. We report end-to-end recognition precision (OCR-P), recall (OCR-R) and harmonic mean (OCR-F1).
As expected, stronger models substantially improve the text restoration performance over the default (Qwen2.5-VL-7B-Instruct~\cite{bai2025qwen2}),
confirming that conditioning quality matters. However, when perfect \emph{ground-truth} (GT) text conditioning is applied to model (UniT) trained on GT text, the OCR-recall is still as low as 0.36. This finding reveals that text hallucination is not merely a conditioning problem. 
Even when the model is provided the correct text, its generative dynamics can produce incorrect characters. 
One hypothesis is that the guidance signal is insufficiently focused on text regions. This motivates an approach that goes beyond conditioning content and directly addresses how to effectively use the prompts to guide the restoration process.
Another issue is that \emph{the model cannot know when or how much to trust its prompt}, suggesting a confidence or uncertainty signal could also be valuable.%

\subsection{Spatially Heterogeneous Guidance Is Needed}\label{sec:finding2}
Standard CFG uses a single scalar guidance scale for the entire image, implicitly assuming that all spatial locations require the same conditioning strength. This assumption is poorly matched to text restoration. Diffusion-based  restoration models, such as UniT, are conditioned on both the low-resolution (LR) input and text prompt. Non-text regions are usually well constrained by the dense signal from the LR input, potentially benefiting less from strong text conditioning. However, text regions require strong guidance to recover discrete character structures, where small stroke-level errors can change the recognized word. %

We evaluate this hypothesis in \cref{fig:ocr_lpips} by comparing several CFG weightings: uniformly low and high, and a simple two-level Text-Background variant, TB CFG, with a larger scale on text and a smaller one elsewhere.
This latter diagnostic is intentionally not our final method; it is used only to test whether text and non-text regions require different guidance strengths.
The results show that spatially varying CFG scale achieves the best tradeoff. Uniformly low CFG preserves image quality but under-recovers text, while uniformly high CFG marginally improves text at the cost of image fidelity. In contrast, \rev{TB CFG} improves the OCR-IQA tradeoff by concentrating strong guidance on text regions and keeping weaker guidance elsewhere. This indicates that global CFG fails not merely because the scalar scale is poorly tuned, but because a spatially heterogeneous guidance policy is necessary for achieving a better OCR-IQA tradeoff. 

As mentioned in \cref{sec:finding1}, since the model cannot reliably determine the correct input prompt at test time, 
it is natural to ask whether all text regions should receive the same guidance.
\cref{fig:confidence} shows that OCR confidence is strongly correlated with correctness: high-confidence detections, from the text spotting module (TSM) in UniT, are much more likely to be correct, whereas low-confidence detections tend to be distorted or hallucinated. 
This suggests that OCR confidence can serve as a reliability signal for deciding how strongly to reinforce each text instance.
These findings motivate the confidence-weighted spatial CFG to be introduced in 
\cref{sec:cwcfg}:
use a low base guidance scale \textit{out}side text regions, apply stronger guidance \textit{in}side text regions, and modulate each text instance by its OCR confidence. We also analyze the confidence score from PaddleOCR model in Supp. \cref{sec:supp-paddleocr-conf}.%

\subsection{Residual Hallucinations Motivate Test-Time Correction}

This analysis shows that spatially heterogeneous guidance improves the OCR-IQA tradeoff by assigning stronger guidance to text regions. However, spatial guidance is preventive rather than corrective: it influences the denoising trajectory, but it does not verify whether the generated text is correct. \rev{We therefore analyze the remaining errors after applying Text-Background (TB) CFG}.

\begin{figure*}[tb]
    \centering
    \begin{subfigure}[t]{0.49\textwidth}
        \centering
        \includegraphics[width=\textwidth]{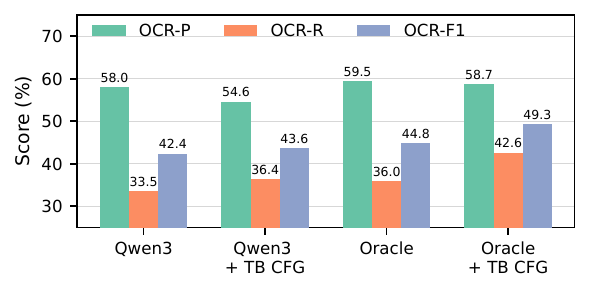}
        \caption{Spatial guidance leaves residual errors}
        \label{fig:ocr_metrics}
    \end{subfigure}
    \hfill
    \begin{subfigure}[t]{0.49\textwidth}
        \centering
        \includegraphics[width=\textwidth]{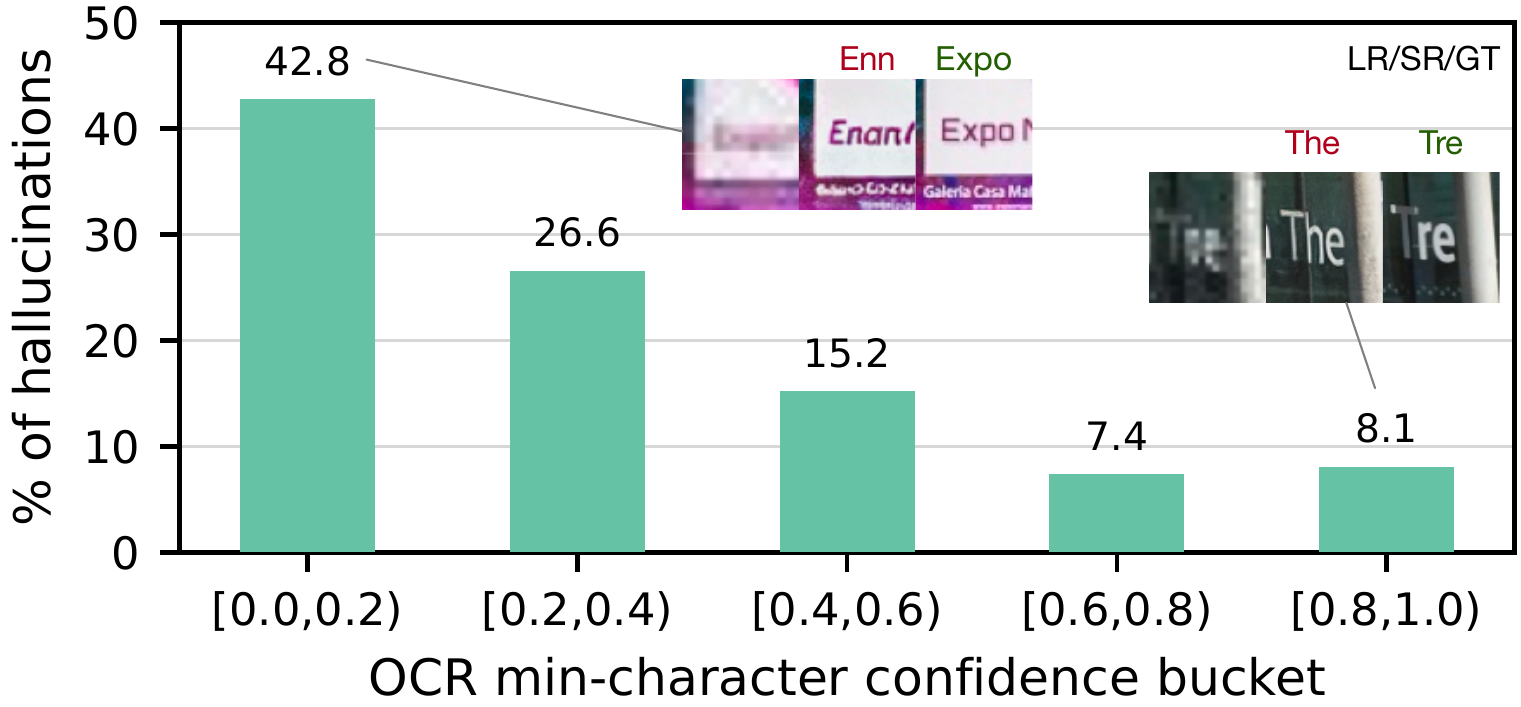}
        \caption{Hallucination composition by confidence bucket}
        \label{fig:halluci_decompose}
    \end{subfigure}
    \caption{
Spatial guidance enhances text recovery but leaves committed hallucinations.
(a) Utilizing Text-Background (TB) CFG with UniT causes a slight drop in precision, regardless of prompt origin, indicating hallucinated text generation.
(b) Generated text errors %
    (with TB CFG and Qwen3-VL-8B prompts)
    decline as confidence increases, yet
a significant number of \textit{high-confidence} hallucinations remain, motivating a mechanism to explicitly locate and rectify them during denoising.
}
\label{fig:ttg_moti}
\end{figure*}

As shown in \cref{fig:ocr_metrics}, \rev{TB CFG} improves OCR recall and F1 over the baseline, confirming that localized guidance helps recover more text instances. Nevertheless, a \textit{precision gap} remains, especially compared with the oracle-prompt setting. This indicates that some residual errors are not merely missing or unreadable text, but incorrect text generations that survive spatial guidance.

\cref{fig:halluci_decompose} further decomposes the residual wrong text instances after \rev{TB CFG}. A significant portion of the errors are high-confidence hallucinations: the generated text is OCR-detectable and visually plausible, yet incorrect. This failure mode is fundamentally different from low-confidence under-restored text.  While low-confidence errors may benefit from stronger guidance, high-confidence hallucinations suggest that the model has already committed to the wrong character structure.

These findings motivate a complementary correction mechanism. Our VLM-guided test-time guidance (\cref{sec:ttg}) addresses this residual failure mode by detecting hallucinated text once it becomes visually identifiable and applying a masked latent correction toward a faithful regression-based reference.

\section{Method}
\label{sec:method}

\begin{figure}%
    \centering
    \includegraphics[width=\textwidth]{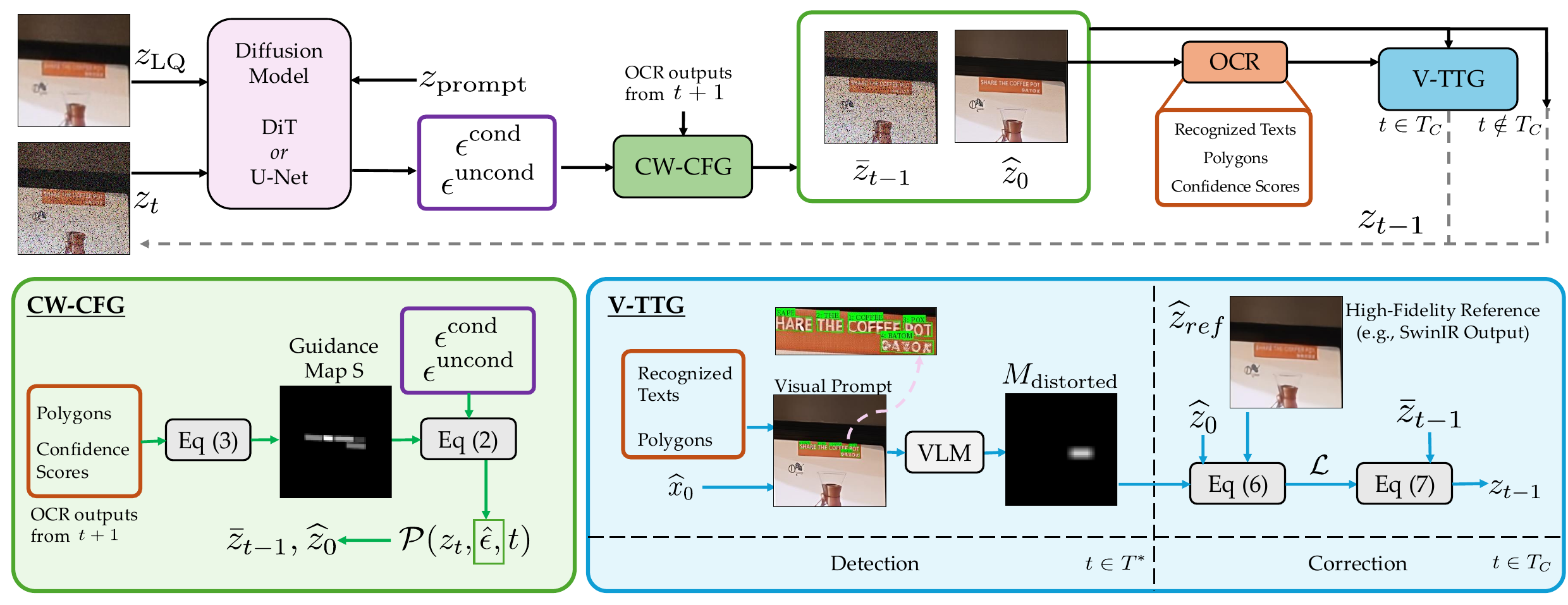}
    \caption{Overview of our \our. \stcfg (\textcolor{green!60!black}{green}) modulates the CFG delta with a spatially varying, confidence-weighted guidance map. %
    \ttg (\textcolor{cyan!60!black}{blue}) intervenes later: it decodes the current prediction, queries a VLM to identify hallucinations,
    and applies gradient-based correction toward a faithful SwinIR reference. The two mechanisms address orthogonal failure modes.}
    \label{fig:pipeline}
\end{figure}

\cref{fig:pipeline} provides an overview of our approach, which we refer to as \textit{HalluciText}. 
It consists of two complementary, training-free interventions that operate at different stages of the denoising pipeline: \stcfg (\cref{sec:cwcfg}) modulates the noise prediction during the guidance phase, while \ttg (\cref{sec:ttg}) corrects the latent representation
afterwards.
Both require an OCR {module} (either the model's built-in text spotter or an off-the-shelf system such as PaddleOCR)\rev{, and \ttg additionally requires} a vision-language model and 
\rev{a} high-fidelity reference image (\eg, from a non-generative restoration method) as input.

\subsection{Confidence-Weighted Classifier-Free Guidance (\stcfg)}
\label{sec:cwcfg}

Standard classifier-free guidance~\cite{ho2022cfg} combines the conditional and unconditional predictions: %
\begin{equation}
    \hat{\epsilon}^{\mkern4mu\text{std}} = \epsilon^{\text{uncond}} + s \cdot (\epsilon^{\text{cond}} - \epsilon^{\text{uncond}}).
    \label{eq:cfg}
\end{equation}
where $\epsilon$ is the noise or velocity prediction, depending on the model type, and $s$ is a scalar scale.
This treats all spatial locations uniformly, distributing guidance across the entire image regardless of content.
As shown in \cref{sec:finding2}, this 
is problematic for %
text-bearing regions.
In contrast,
\stcfg replaces the scalar $s$ with a spatially varying guidance scale map $\smap \in \mathbb{R}^{H \times W}$:
\begin{equation}
    \hat{\epsilon}\,(x,y) = \epsilon^{\text{uncond}}(x,y) + \smap \odot \bigl(\epsilon^{\text{cond}}(x,y) - \epsilon^{\text{uncond}}(x,y)\bigr),
    \label{eq:stcfg}
\end{equation}
where $\odot$ is the Hadamard product.
{
Finally, we denoise $\zt$ using $\hat{\epsilon}$,
to obtain
$ %
    \bar{z}_{t-1} = \mathcal{P}_{t\rightarrow t-1}(\zt, \hat{\epsilon}, t),
    \label{eq:zintermediate}
$ %
where $\mathcal{P}$ represents the 
generative step of a diffusion or flow-matching model.
}

\paragraph{Guidance map construction.}
{The OCR module provides a set of $N$ detected text instances. Each comes with a polygon $P_j$ and a confidence score $c_j$, %
computed as the minimum over per-character scores from the OCR module}. 
Given the set of detected instances,
we construct $\smap$ as follows:
\begin{equation}
    \smap = s_{\text{base}} + \sum_{j=1}^{N} \mathbf{1}_{P_j}(x,y) \cdot c_j \cdot (s_{\text{text}} - s_{\text{base}}),
    \label{eq:guidance_map}
\end{equation}
where $\mathbf{1}_{P_j}$ is the indicator function for the {region enclosed by} polygon $P_j$, $s_{\text{text}}$ is the maximum guidance scale for text regions, and $s_{\text{base}}$ is the baseline guidance scale for non-text regions.
For overlapping polygons, the maximum confidence value is taken at each spatial location.
To avoid discontinuities at polygon boundaries, we apply Gaussian blurring with kernel size $k_{\text{blur}}$ to the binary polygon masks before constructing the map.

\paragraph{Confidence weighting rationale.}%
The weight $c_j$ serves two purposes.
First, it prevents amplification of uncertain or incorrect OCR predictions: if the TSM is unsure about a word, applying strong guidance based on that prediction could reinforce a hallucination.
Second, it provides a smooth, data-driven modulation rather than a binary text/non-text distinction, which is more robust to imperfect polygon boundaries.
The analysis in \cref{sec:finding2} validates that $c_j$ is a reliable proxy for correctness.

\newcommand{\balpha}{\bar{\alpha}}

\subsection{VLM-Guided Test-Time Guidance (\ttg)}
\label{sec:ttg}

While \stcfg improves text recall by strengthening guidance in text regions, it cannot correct text that has already been hallucinated with high confidence.
\ttg addresses this complementary failure mode via identifying and correcting hallucinated regions, {by pulling the denoising direction towards a non-generative, faithfully restored reference (\eg, SwinIR~\cite{liang2021swinir} SR outputs).}

\paragraph{Step 1: Decode and assess.}
For designated times $t \in T^{*}$,
we predict the
clean latent~\cite{liuflow,song2020denoising}:
\begin{equation}
    \zpred = \mathcal{P}_{t\rightarrow 0}(\zt, \hat{\epsilon}, t)
    \label{eq:zpred}
\end{equation}
for a flow (\eg, UniT) or diffusion (\eg, TeReDiff) model. %
We decode this to pixel space via the VAE decoder, 
$\hat{x}_0 = \mathcal{D}(\zpred)$, and
then overlay the TSM/OCR polygon annotations with text labels on $\hat{x}_0$ (a form of visual prompting, similar in spirit to previous work~\cite{yang2023set, cai2024vip}) and query a vision-language model (\eg, Qwen3-VL-8B~\cite{yang2025qwen3}) with the question: \emph{``Which of the labeled text regions appear distorted, garbled, or hallucinated?''}
The VLM returns the indices of regions it identifies as problematic.

\paragraph{Step 2: Construct correction mask.}
Let $\mathcal{I}_{\text{distorted}} \subset \{1, \ldots, N\}$ denote the indices flagged by the VLM.
We construct a binary mask in latent space:
\begin{equation}
    M_{\text{distorted}} = \bigcup_{j \in \mathcal{I}_{\text{distorted}}} \text{Downsample}(P_j),
    \label{eq:mask}
\end{equation}
where $\text{Downsample}(\cdot)$ projects the polygon from pixel space to the latent spatial dimensions. To mitigate potential boundary artifacts and ensure a smooth transition between the masked and unmasked regions, we apply a 5×5 average pooling operation to the binary mask, effectively feathering its edges.

\paragraph{Step 3: Gradient-based correction.} 
At every corrective time step $t\in T_C$, 
we compute a masked loss against a faithful reference latent, $\zref$, obtained by encoding the SwinIR~\cite{liang2021swinir} SR output:
\begin{equation}
    \mathcal{L} = \| M_{\text{distorted}} \odot (\zpred - \zref) \|_2^2 \, / \, |M_{\text{distorted}}|.
    \label{eq:ttg_loss}
\end{equation}
Next, similar to prior guidance 
approaches~\cite{patel2025flowchef,li2024flowdreamer,chung2023diffusion,poole2022dreamfusion},
we apply the following %
update for $z_t$:
\begin{equation}
    z_{t-1} = %
    \bar{z}_{t-1} - \lambda \, C_t \widehat{\nabla}_{\zpred} \mathcal{L},
    \label{eq:ttg_update}
\end{equation}
where $\lambda$ is the guidance scale, $\bar{z}_{t-1}$ is the intermediate latent after \stcfg, $\widehat{\nabla}_{\zpred} \mathcal{L} = {\nabla}_{\zpred} \mathcal{L} / \| {\nabla}_{\zpred} \mathcal{L} \|_2$, 
and 
$C_t = 1-\sigma_t$ for flow~\cite{lipmanflow} 
or $C_t = 1/\gamma_t$, with posterior mean coefficient $\gamma_t = \beta_t \sqrt{\balpha_{t-1}} / (1-\balpha_t)$, for DDPM~\cite{ho2020denoising}. %
The correction pulls the hallucinated regions toward the SwinIR reference while leaving non-flagged regions unchanged.

\paragraph{Why SwinIR as reference?}
SwinIR is an SR model trained with 
pixel-level error, %
producing less sharp but \emph{faithful} outputs\rev{, \ie,} it does not hallucinate content~\cite{ren2025hallucination}.
In text regions, its output may be too blurry to read, but the underlying 
structure faithfully reflects the input.
By guiding hallucinated regions towards it, we replace sharp-but-wrong text with blurry-but-correct structure 
(see also \cref{fig:teaser}).

\section{Experiments}
\label{sec:experiments}

\paragraph{Datasets.}
We evaluate on two benchmarks from the text-aware image restoration literature~\cite{kim2025unified,min2025tair}.
\textbf{SA-Text-Test}~\cite{min2025tair} provides 1,000 
scene text 
images with synthetic degradations at three severity levels (L1, L2, L3), as used in DASR~\cite{jie2022DASR} and FaithDiff~\cite{chen2025faithdiff}, 
where L3 is the most severe level.
\textbf{Real-Text}~\cite{min2025tair} contains 847 real-world text images with more diverse and challenging degradations.

\paragraph{Metrics.}
For \emph{end-to-end text recognition}, we report OCR precision (OCR-P), OCR recall (OCR-R), and OCR H-mean (OCR-F1) using the off-the-shelf TESTR checkpoint~\cite{Zhang_2022_CVPR}, following~\cite{kim2025unified,min2025tair}. %
For \emph{image quality assessment (IQA)}, we report both reference-based metrics (PSNR, SSIM, LPIPS~\cite{zhang2018unreasonable}, and DISTS~\cite{ding2020iqa}) and no-reference metrics (MUSIQ~\cite{ke2021musiq}, CLIPIQA~\cite{wang2023exploring}, and QAlign~\cite{wu2024qalign}). %

\paragraph{Baselines and configurations.}
We apply our method on top of two base models: UniT~\cite{kim2025unified} and TeReDiff~\cite{min2025tair}.
Our full configuration uses Qwen3-VL-8B-Instruct~\cite{yang2025qwen3} as the VLM for generating the initial prompt and for providing test-time guidance. Our spatially-aware \stcfg is applied with $s_\text{text}{=}7.5$ and $s_\text{base}{=}1.0$. \ttg is applied over denoising steps $T_C=[10,40]$,
{where the VLM mask is recomputed only every $K{=}10$ steps to reduce inference cost ($T^*{=}\{ 10,20,30 \}$).}
We also replace the built-in TSM in UniT with PaddleOCR~\cite{cui2025paddleocr} for text detection, as denoted by \our\textsuperscript{\textdagger}.

{
\setlength{\tabcolsep}{0.04in}
\fontsize{9}{10}\selectfont
\aboverulesep = 0mm
\belowrulesep = 0mm %
\begin{table*}[t]
    \centering
    \caption{
    \textbf{SR results on Real-Text dataset~\cite{min2025tair}.} We evaluate on FR-IQA, NR-IQA, and end-to-end text recognition metrics, including recognition precision (OCR-P), recognition recall (OCR-R) and recognition F1 (OCR-F1). We divide results into base SR models and our adapted models, as denoted by \textbf{\our (ours)}. Our method improves recognition performance while maintaining similar perceptual quality. \textsuperscript{\textdagger} denotes replacing UniT's TSM with PaddleOCR.
    }%
    \begin{adjustbox}{max width=\linewidth}
    \sisetup{
        detect-weight, %
        mode=text,
        input-symbols={}, %
        table-format=2.3, %
        text-series-to-math = true,
        propagate-math-font = true,
    }
    \begin{tabular}{@{}lS[table-format=2.2]S[table-format=1.3]S[table-format=1.3]S[table-format=1.3]cS[table-format=2.2]S[table-format=1.3]S[table-format=1.3]cS[table-format=2.2]S[table-format=2.2]S[table-format=2.2]@{}}
    \toprule
      & \multicolumn{4}{c}{FR-IQA} & \phantom{abc}& \multicolumn{3}{c}{NR-IQA} & \phantom{abc} & \multicolumn{3}{c}{Text Recognition}\\
      \cmidrule{2-5} \cmidrule{7-9} \cmidrule{11-13}
       & {PSNR $\uparrow$} & {SSIM $\uparrow$} & {LPIPS $\downarrow$} & {DISTS $\downarrow$} && {MUSIQ $\uparrow$} & {CLIPIQA $\uparrow$} & {QAlign $\uparrow$} &&  {OCR-P $\uparrow$} & {OCR-R $\uparrow$ }& {OCR-F1 $\uparrow$ } \\\hline %
      Bicubic & 27.86 & 0.858 & 0.362 & 0.246 && 24.13 & 0.283 & 1.621 && 68.84 & 22.13 & 33.50 \\
      Swin2SR \cite{conde2022swin2sr} & 27.64 & 0.879 & 0.248 & 0.240 && 48.43 & 0.367 & 2.509 && 63.87 & 30.75 & 41.51 \\
      Real-ESRGAN \cite{wang2021realesrgan} & 25.69 & 0.846 & 0.231 & 0.213 && 58.58 & 0.580 & 3.228 && 58.85 & 30.43 & 40.11 \\
      StableSR \cite{wang2024exploiting} & 26.44 & 0.826 & 0.264 & 0.223 && 57.12 & 0.592 & 3.026 && 58.10 & 36.30 & 44.68 \\
      PASD \cite{yang2024pasd} & 26.15 & 0.831 & 0.265 & 0.222&& 57.01 & 0.528 & 3.208 && 59.81 & 39.90 & 47.87 \\
      SeeSR \cite{wu2024seesr} & 25.69 & 0.829 & 0.279 & 0.254 && 67.09 & 0.654 & 3.667 && 54.94 & 37.75 & 44.75 \\
      FaithDiff~\cite{chen2025faithdiff} & 25.75 & 0.795 & 0.297 & 0.243 && 64.94 & 0.604 & 3.486 && 56.88 & 39.85 & 46.87 \\
      DiT4SR~\cite{duan2025dit4sr} & 24.36 &0.782 &0.296 &0.238 && 63.88 & 0.625 & 3.397 && 53.99 & 43.35 & 48.09\\

      SUPIR \cite{yu2024scaling} &24.19 & 0.705 & 0.394 & 0.279 && 59.46 & 0.662 & 3.480&& 44.13 & 35.43 & 39.31 \\

      PiSA-SR \cite{sun2024pisasr} & 26.46 & 0.851& 0.241 & 0.206 && 64.37 & 0.611 & 3.260 && 54.71 & 40.98 & 46.86\\

    \rowcolor{pink!25}TeReDiff \cite{min2025tair} & 24.99 & 0.810 & 0.285 & 0.238 && \textbf{62.14} & \textbf{0.647} & \textbf{3.558} && 55.96 & 42.49 & 48.30 \\

    \rowcolor{pink!25}\quad\textbf{+\our (ours)} & \textbf{25.07}  & \textbf{\rev{0.819}} & \textbf{\rev{0.276}} & \textbf{0.234} && \rev{61.36} & \rev{0.614} & \rev{3.416} && \textbf{\rev{69.14}} & 
    \textbf{\rev{42.60}} & \textbf{\rev{52.72}} \\

     \rowcolor{orange!17}UniT~\cite{kim2025unified} & 24.50 & 0.650 & 0.435 & 0.282 && \textbf{58.17} & \textbf{0.664} & \textbf{3.222} && 69.70 & 43.73 & 53.74 \\
     \rowcolor{orange!17}\quad\textbf{+\our\textsuperscript{\textdagger} (ours)} & \textbf{24.66} & \textbf{0.660} & \textbf{0.427} & \textbf{0.277} && 57.93 & 0.653 & 3.205 && 70.97 & 46.74 & 56.36 \\
    \rowcolor{orange!17}\quad\textbf{+\our (ours)} & 24.65 & 0.658 & 0.429 & 0.278 && 57.86 & 0.652 & 3.190 && \textbf{72.75} & \textbf{47.01} & \textbf{57.11} \\

    \bottomrule   
    \end{tabular}
    \end{adjustbox}
    \vspace{-0.8em}

    \label{tab:real-text-main}
\end{table*}
}

{
\setlength{\tabcolsep}{0.04in}
\fontsize{9}{10}\selectfont
\aboverulesep = 0mm
\belowrulesep = 0mm %
\begin{table*}[t]
    \centering
    \caption{
    \textbf{SR results on SA-Text-Test~\cite{min2025tair}.} %
    See \cref{tab:real-text-main} for notation.
    Our method improves recognition performance while maintaining perceptual quality. 
    Inputs are under level-2 degradation.
    }%
    \begin{adjustbox}{max width=\linewidth}
    \sisetup{
        detect-weight, %
        mode=text,
        input-symbols={}, %
        table-format=2.3, %
        text-series-to-math = true,
        propagate-math-font = true,
    }
    \begin{tabular}{@{}lS[table-format=2.2]S[table-format=1.3]S[table-format=1.3]S[table-format=1.3]cS[table-format=2.2]S[table-format=1.3]S[table-format=1.3]cS[table-format=2.2]S[table-format=2.2]S[table-format=2.2]@{}}
    \toprule
      & \multicolumn{4}{c}{FR-IQA} & \phantom{abc}& \multicolumn{3}{c}{NR-IQA} & \phantom{abc} & \multicolumn{3}{c}{Recognition}\\
      \cmidrule{2-5} \cmidrule{7-9} \cmidrule{11-13}
       & {PSNR $\uparrow$} & {SSIM $\uparrow$} & {LPIPS $\downarrow$} & {DISTS $\downarrow$} && {MUSIQ $\uparrow$} & {CLIPIQA $\uparrow$} & {QAlign $\uparrow$} &&  {OCR-P $\uparrow$} & {OCR-R $\uparrow$ }& {OCR-F1 $\uparrow$ } \\\hline
      Bicubic & 23.75 & 0.642 & 0.675 & 0.307 && 24.66 & 0.407 & 1.370 && 54.90 & 12.19 & 19.96 \\
      Swin2SR \cite{conde2022swin2sr} & 24.11 & 0.708 & 0.387 & 0.258 && 55.09 & 0.322 & 2.880 && 49.32 & 13.24 & 20.87 \\
      Real-ESRGAN \cite{wang2021realesrgan} & 22.73 & 0.676 & 0.257 & 0.182 && 70.13 & 0.577 & 3.901 && 39.81 & 13.19 & 19.82 \\
      StableSR \cite{wang2024exploiting} & 22.09 & 0.621 & 0.263 & 0.177 && 71.50 & 0.685 & 3.917 && 34.25 & 15.87 & 21.69 \\
      PASD \cite{yang2024pasd} & 22.44 & 0.635 & 0.295 & 0.177 && 71.70 & 0.642 & 4.176 && 35.05 & 17.86 & 23.66  \\
      SeeSR \cite{wu2024seesr} & 22.62 & 0.652 & 0.257 & 0.173 && 73.85 & 0.688 & 4.464 && 32.58 & 17.00 & 22.34 \\
      FaithDiff~\cite{chen2025faithdiff} & 22.63 & 0.633 & 0.253 & 0.172 && 73.85 & 0.649 & 4.213 && 36.68 & 19.72 & 25.65 \\
      DiT4SR~\cite{duan2025dit4sr} & 20.98 & 0.602 & 0.291 & 0.185 && 73.05 & 0.657 & 4.035 && 35.64 & 21.21 & 26.60 \\

      SUPIR \cite{yu2024scaling} & 21.21 & 0.551 & 0.344 & 0.202 && 71.34 & 0.744 & 4.372 && 24.81 & 17.72 & 20.68 \\
      PiSA-SR \cite{sun2024pisasr} & 23.02 & 0.667 & 0.227 & 0.161 && 73.36 & 0.673 &4.265 && 34.33 & 18.22 & 23.81 \\

     \rowcolor{pink!25}TeReDiff \cite{min2025tair} & \textbf{22.37} & \textbf{0.649} & \textbf{0.234} & \textbf{0.153} && \textbf{72.48} & \textbf{0.703} & \textbf{4.390} && 35.70 & \rev{\textbf{21.17}} & 26.58 \\
     \rowcolor{pink!25}\quad\textbf{+\our (ours)} & \rev{22.28} & \rev{0.647} & \rev{0.244} & 0.159 && \rev{71.09} & \rev{0.671} & \rev{4.195} && \textbf{\rev{52.77}} & \textbf{\rev{21.17}} & \textbf{\rev{30.22}}  \\

    \rowcolor{orange!17}UniT~\cite{kim2025unified} & 21.62 & 0.572 & \textbf{0.285} & 0.184 && \textbf{70.15} & \textbf{0.706} & \textbf{3.982} && 47.08 & 22.62 & 30.56 \\
    \rowcolor{orange!17}\quad\textbf{+\our\textsuperscript{\textdagger} (ours)} & 21.72 & \textbf{0.576} & \textbf{0.285} & \textbf{0.182} && 69.80 & 0.698 & 3.951 && 50.85 & 24.52 & 33.09 \\
    \rowcolor{orange!17}\quad\textbf{+\our (ours)} & \textbf{21.76} & \textbf{0.576} & \textbf{0.285} & \textbf{0.182} && 69.51 & 0.697 & 3.915 && \textbf{54.09} & \textbf{24.89} & \textbf{34.09} \\
      \bottomrule   
    \end{tabular}

    \end{adjustbox}
    \vspace{-0.8em}

    \label{tab:syn-text-main-lv2}
\end{table*}
}

\textbf{Main Results}. We present the SR results for Real-Text and SA-Text-Test (level 2) in \cref{tab:real-text-main} and \cref{tab:syn-text-main-lv2}. On Real-Text, applying \our to UniT raises OCR-F1 from 53.74 to 57.11, while on SA-Text-Test, OCR-F1 improves 3.53 points. Applied to TeReDiff, \our delivers even larger absolute gains: \rev{$+4.42$} OCR-F1 on Real-Text (48.30 $\to$ \rev{52.72}) and \rev{$+3.64$} on SA-Text-Test (26.58 $\to$ \rev{30.22}), demonstrating that the improvements are not unique to UniT. The gains are predominantly driven by large precision increases, consistent with \our's design, where we selectively replace VLM-flagged hallucinations with structurally faithful content from the SwinIR reference without disturbing correctly restored text. For TeReDiff, the precision jump is substantially larger (\rev{$+13.18$} on Real-Text and \rev{$+17.07$} on SA-Text-Test), suggesting that TeReDiff's baseline produces more textual hallucinations that \our can correct.

Across both benchmarks, applying \our preserves the reference-based IQA metrics. However, we observe a small decline in NR-IQA metrics.
NR-IQA rewards perceptual plausibility without access to a ground-truth reference, so hallucinated text that is sharp and stylistically plausible can score well even when factually incorrect~\cite{chen2025srsr}.
Replacing these regions with faithful SwinIR content therefore yields a marginal NR-IQA drop concentrated in corrected text regions.
To verify that non-text background quality is unaffected, we conduct a controlled experiment where we substitute text regions in \rev{both outputs} with ground-truth crops and re-evaluate in~\cref{tab:background-iqa}. Results demonstrate that NR-IQA metrics remain similar relative to the baseline, confirming that \our does not degrade non-text areas.

{
\setlength{\tabcolsep}{0.04in}
\fontsize{9}{10}\selectfont
\aboverulesep = 0mm
\belowrulesep = 0mm %
\begin{table*}[t]
    \centering
    \caption{
    \textbf{\rev{IQA results for non-text regions on Real-Text~\cite{min2025tair}.}} To benchmark the impact of our method on non-text regions, we substitute text regions in \rev{both} outputs with ground truth text regions and evaluate the blended output on FR-IQA and NR-IQA metrics. We divide results into base SR models and our adapted models, as denoted by \textbf{+\stcfg + \ttg (ours)}. Our method demonstrates comparable image quality in the background region against baseline models.
    }
    \begin{adjustbox}{max width=1.0\linewidth}
    \sisetup{
        detect-weight, %
        mode=text,
        input-symbols={}, %
        table-format=2.3, %
        text-series-to-math = true,
        propagate-math-font = true,
    }
    \begin{tabular}{@{}lS[table-format=2.2]S[table-format=1.3]S[table-format=1.3]S[table-format=1.3]cS[table-format=2.2]S[table-format=1.3]S[table-format=1.3]@{}}
    \toprule
      & \multicolumn{4}{c}{FR-IQA} & \phantom{abc}& \multicolumn{3}{c}{NR-IQA} \\
      \cmidrule{2-5} \cmidrule{7-9} 
       & {PSNR $\uparrow$} & {SSIM $\uparrow$} & {LPIPS $\downarrow$} & {DISTS $\downarrow$} && {MUSIQ $\uparrow$} & {CLIPIQA $\uparrow$} & {QAlign $\uparrow$} \\\hline %
    TeReDiff \cite{min2025tair} & \rev{26.19} & \rev{0.830} & \rev{0.263} & 0.213 && \rev{59.49} & \rev{0.614} & \rev{3.281} \\

    \quad\textbf{+\our (ours)} & \rev{26.21} & \rev{0.837} & 0.253 & 0.210 && \rev{59.27} & \rev{0.597} & \rev{3.231} \\
    UniT~\cite{kim2025unified} & \rev{25.37} & \rev{0.677} & 0.411 & 0.254 && \rev{57.18} & \rev{0.619} & \rev{3.081} \\
    \quad\textbf{+\our (ours)} & \rev{25.45} & \rev{0.681} & 0.407 & 0.252 && \rev{57.10} & \rev{0.617} & \rev{3.076} \\

    \bottomrule   
    \end{tabular}
    \end{adjustbox}
    \vspace{-1.5ex}

    \label{tab:background-iqa}
\end{table*}
}

{
\setlength{\tabcolsep}{0.04in}
\fontsize{9}{10}\selectfont
\aboverulesep = 0mm
\belowrulesep = 0mm %
\begin{table*}[t]
    \centering
    \caption{
    \textbf{\rev{Detection vs. recognition on Real-Text.}} \rev{Det-P/R/H are polygon precision, recall and H-mean at IoU 0.5. E2E is end-to-end spotting under the ``None'' and ``Full'' lexicons of the TESTR protocol; E2E ``None'' P/R/F1 are the OCR-P/R/F1 reported throughout the paper. Note that detection metrics do not penalize (and in fact prefer) hallucinations, as discussed in the main text.}
    }
    \begin{adjustbox}{max width=1.0\linewidth}
    \sisetup{
        detect-weight, %
        mode=text,
        input-symbols={}, %
        table-format=2.2, %
        text-series-to-math = true,
        propagate-math-font = true,
    }
    \begin{tabular}{@{}lS[table-format=2.2]S[table-format=2.2]S[table-format=2.2]cS[table-format=2.2]S[table-format=2.2]S[table-format=2.2]cS[table-format=2.2]@{}}
    \toprule
      & \multicolumn{3}{c}{Detection} & \phantom{abc} & \multicolumn{3}{c}{E2E ``None''} & \phantom{abc} & {E2E ``Full''} \\
      \cmidrule{2-4} \cmidrule{6-8} \cmidrule{10-10}
      {Configuration} & {P $\uparrow$} & {R $\uparrow$} & {H $\uparrow$} && {P $\uparrow$} & {R $\uparrow$} & {F1 $\uparrow$} && {F1 $\uparrow$} \\\hline
    UniT~\cite{kim2025unified} & 91.16 & 57.19 & 70.28 && 69.70 & 43.73 & 53.74 && 58.77 \\
    \quad+ Qwen3-VL + \stcfg & \bfseries 91.28 & \bfseries 59.72 & \bfseries 72.20 && 71.36 & 46.69 & 56.45 && 61.46 \\
    \quad+ Qwen3-VL + \ttg & 91.11 & 56.33 & 69.62 && 71.60 & 44.26 & 54.71 && 59.90 \\
    \rowcolor{orange!17} \quad\textbf{+ Qwen3-VL + \stcfg + \ttg (ours)} & 91.17 & 58.91 & 71.57 && \bfseries 72.75 & \bfseries 47.01 & \bfseries 57.11 && \bfseries 61.96 \\
    \bottomrule
    \end{tabular}
    \end{adjustbox}
    \vspace{-2.5ex}
    \label{tab:det_vs_e2e}
\end{table*}
}

Replacing UniT's built-in TSM with PaddleOCR (\our\textsuperscript{\textdagger}) achieves OCR-F1 of 56.36 on Real-Text and 33.09 on SA-Text-Test, both within one point of the TSM-based variant. \rev{PaddleOCR is a fairly weak spotter on degraded text, inferior to the diffusion TSMs on degraded images in both detection and recognition (Supp.~\cref{sec:robust_spotter}), yet using it with \our still improves OCR-F1 by 2.62 and 2.53 points over the baseline model, \ie, our method is still beneficial even with a non-degradation-specialized, off-the-shelf spotter.} This confirms that \our 
is not reliant on the peculiarities of ``built-in'' latent-space OCR modules jointly trained with diffusion models, and could be extended to SR models without native text-awareness.

\rev{
\textbf{Detection vs. Recognition.}
\label{sec:det_vs_rec}
Our OCR-P/R/F1 follows the TESTR~\cite{Zhang_2022_CVPR} end-to-end evaluation protocol used by TeReDiff~\cite{min2025tair} and UniT~\cite{kim2025unified}, so the numbers are directly comparable to prior work.
We report end-to-end metrics in our main results rather than detection because detection alone does not penalize hallucinations: a model that renders sharp but wrong text in regions likely to contain text scores well on detection, no matter how unrelated the rendered content is to the true text, as long as it is detectable.
To disentangle the two, \cref{tab:det_vs_e2e} adds detection-only polygon precision, recall and H-mean at IoU 0.5, and end-to-end spotting under the standard ``None'' and ``Full'' lexicons on Real-Text.
The gap between detection and end-to-end isolates recognition.
\stcfg improves both detection and recognition, while \ttg's gains concentrate in end-to-end recognition.
\ttg slightly reduces detection (Det-H 69.62 vs.\ 70.28) while improving the end-to-end result: when activated, it replaces sharp but unsupported text with blurrier but faithful content.
}

\textbf{Inference Cost Analysis}.
\stcfg requires two model calls per denoising step, adding consistent but modest overhead compared to models that do not use CFG.
\ttg invokes a VLM for each $t\in T^*$; however, we substantially reduce this cost by keeping $|T^*|$ small.
Overall, our method takes ${\sim}$10.4s per image compared to ${\sim}6.6$s for UniT.
While this cost is non-trivial, 
in many scenarios it may be a worthwhile tradeoff to obtain 
\rev{strong text recognition performance among restoration methods on these benchmarks.}
See Supp.~\cref{sec:runtime} for details.

{
\setlength{\tabcolsep}{0.04in}
\fontsize{9}{10}\selectfont
\aboverulesep = 0mm
\belowrulesep = 0mm %
\begin{table*}[t]
    \centering
    \caption{\textbf{Ablation studies}. We investigate the impact of different components in our design; while each module provides gains, their integration is crucial for achieving optimal performance. \rev{TB CFG and STCFG-style are binary guidance maps that replace the confidence-weighted map of \stcfg.}} %
    \begin{adjustbox}{max width=\linewidth}
    \begin{tabular}{@{}lrrrrcrrrcrrr@{}}
    \toprule
      & \multicolumn{4}{c}{FR-IQA} & \phantom{abc}& \multicolumn{3}{c}{NR-IQA} & \phantom{abc} & \multicolumn{3}{c}{Recognition}\\
      \cmidrule{2-5} \cmidrule{7-9} \cmidrule{11-13}
       & PSNR $\uparrow$ & SSIM $\uparrow$ & LPIPS $\downarrow$ & DISTS $\downarrow$ && MUSIQ $\uparrow$ & CLIPIQA $\uparrow$ & QAlign $\uparrow$ &&  OCR-P $\uparrow$ & OCR-R $\uparrow$ & OCR-F1 $\uparrow$  \\\hline %
      
      UniT \cite{kim2025unified} & 21.62 & 0.572 & 0.285 & 0.184 && 70.15 & 0.706 & 3.982 && 47.08 & 22.62 & 30.56 \\
      + Qwen3-VL  & 21.62 & 0.572 & 0.285 & 0.184 && 70.17 & 0.706 & 3.982 && 48.87 & 23.44 & 31.68 \\
      + Qwen3-VL + \rev{TB CFG}  & 21.58 & 0.572 & 0.285 & 0.183 && 70.38 & 0.705 & 4.016 && 45.71 & 25.11 & 32.42 \\
      + Qwen3-VL + \rev{STCFG-style}  & \rev{21.57} & \rev{0.570} & \rev{0.287} & \rev{0.183} && \rev{70.27} & \rev{0.707} & \rev{4.008} && \rev{46.76} & \rev{24.84} & \rev{32.45} \\
      + Qwen3-VL + \stcfg & 21.60 & 0.572 & 0.285 & 0.183 && 70.33 & 0.705 & 4.004 && 49.50 & 24.66 & 32.92 \\
      + Qwen3-VL + \ttg  & 21.77 & 0.576 & 0.286 & 0.183 && 69.32 & 0.696 & 3.889 && 53.86 & 22.76 & 31.99 \\
      \rowcolor{orange!17}+ Qwen3-VL + \stcfg + \ttg  & 21.76 & 0.576 & 0.285 & 0.182 && 69.51 & 0.697 & 3.915 && 54.09 & 24.89 & 34.09\\

      \bottomrule   
    \end{tabular}

    \end{adjustbox}
    \vspace{-0.8em}

    \label{tab:ablation_v2}
\end{table*}
}

\textbf{Ablation Study}. \cref{tab:ablation_v2} ablates each component of our method, evaluated on SA-Text-Test level 2.
We build up from the UniT baseline by first swapping the VLM to Qwen3-VL-8B-Instruct~\cite{yang2025qwen3}, then adding \stcfg and \ttg in isolation and in combination. 

Upgrading to Qwen3-VL alone yields a modest OCR-F1 gain, confirming that a stronger VLM provides better initial text prompts. Adding \rev{Text-Background (TB) CFG (\cref{sec:finding2})} on top raises OCR recall by 1.67 points, while hurting the OCR precision by 3.16 points. \rev{The STCFG-style map, which follows SRSR~\cite{chen2025srsr} and assigns the unconditional prediction to the background ($s_\text{base}{=}0$), shows similar trends as TB CFG, suggesting that a binary text mask is not enough to suppress hallucinated text.} However, our \stcfg can improve both OCR precision and recall, highlighting the benefit of using OCR confidence to reweigh the guidance. Adding \ttg alone significantly improves OCR-P as gradient corrections selectively pull hallucinated regions toward the faithful SwinIR reference without modifying well-recovered text. 

The full method (+\stcfg+\ttg) achieves the best OCR precision and OCR recall simultaneously, confirming that the two components address complementary failure modes rather than competing with each other.
Throughout, \our achieves similar IQA performance as the UniT baseline, showing that neither modification introduces visible artifacts in non-text regions (also See \cref{tab:background-iqa}). %

\begin{figure}[t]
    \centering
    \includegraphics[width=0.99\textwidth]{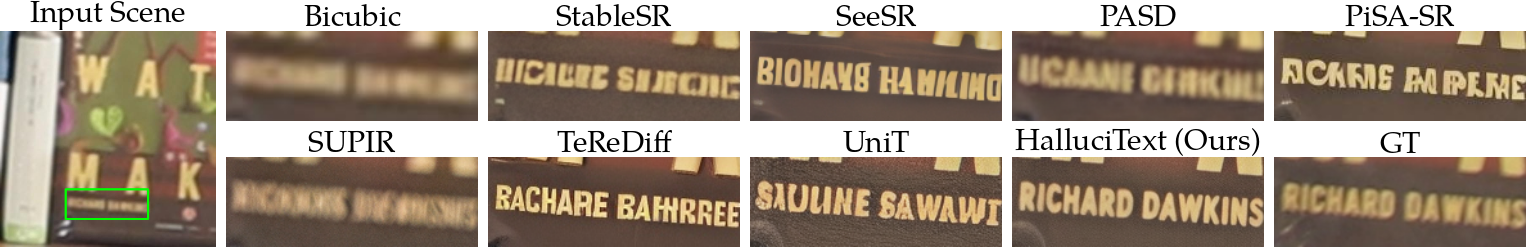}
    \includegraphics[decodearray={0 1.5 0 1.5 0 1.5}, width=0.99\textwidth]{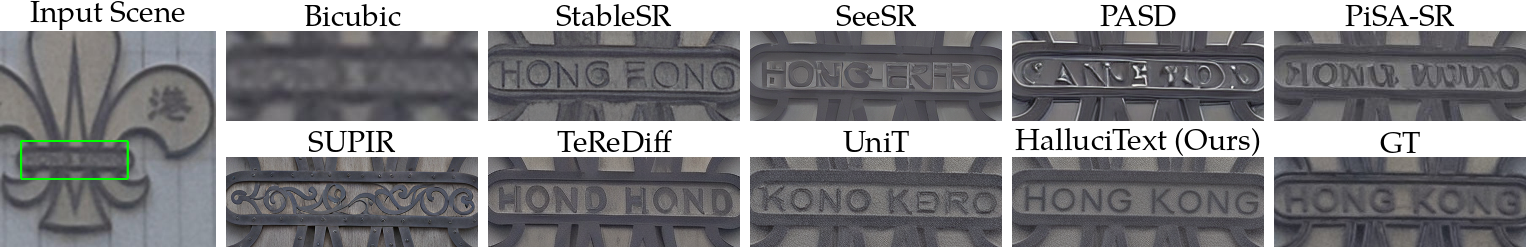}
    \caption{Qualitative comparisons on real-world images from Real-Text. 
    Our \our approach (based on UniT) consistently recovers high-fidelity text, compared to its hallucination-prone counterparts.
    See also \cref{fig:teaser} for examples from SA-Text-Test and Supp~\cref{app:qualitative} for additional visualizations.
    }
    \vspace{-1ex}
    \label{fig:qualitative}
\end{figure}

\textbf{Qualitative Results}. \cref{fig:teaser,fig:qualitative} show qualitative comparisons between \our and baselines. Text-unaware methods (StableSR, SeeSR, PASD, PiSA-SR, SUPIR) suffer from jarring text hallucinations, while text-aware methods (TeReDiff, UniT) struggle in cases with insufficient LR signals. UniT+\our provides the most faithful restoration by correcting hallucinations when signal is present and avoiding false details otherwise. Our localized intervention also preserves non-text quality. See Supp.~\cref{app:qualitative} for more examples.

\section{Conclusion}
\label{sec:conclusion}

We presented the first systematic study of text hallucination in diffusion-based image restoration.
Our analyses revealed the utility of spatially targeted guidance,
including its effect on hallucinations,
and that OCR confidence reliably predicts word-level correctness.
Grounded in these findings, we proposed two complementary, training-free interventions: 
\stcfg, 
which improves text recall via spatially adapted confidence-weighted guidance, 
and \ttg, which improves text precision by leveraging a VLM to identify and correct hallucinated regions via latent optimization.
The two methods are complementary, addressing orthogonal failure modes without interference.
We demonstrated effectiveness on two text-aware models, UniT and TeReDiff, achieving  up to 4.42 points of text recognition F1 improvement on standard benchmarks, without degrading image quality.

\bibliographystyle{unsrt}
\bibliography{main}

\newpage
\appendix
\clearpage
{
\begin{center}
\large{\textbf{HalluciText: Mitigating Text Hallucinations in Diffusion-Based \\ Image Restoration}} \\
\vspace{-5pt}

\begin{center}
\large{Supplementary Material}
\end{center}
\end{center}
}
\setcounter{section}{0}
\renewcommand\thesection{\Alph{section}}

\section{Limitations, Future Work, and Broader Impacts} 
Our method has a few primary limitations. Both \stcfg and \ttg incur additional inference-time overhead from diffusion model and VLM forward passes. Moreover, \ttg's success depends on the VLM's ability to accurately localize hallucinations; misidentifications by the VLM can lead to suboptimal corrections. \rev{The two error types are not symmetric: a false positive pulls correct text toward the SwinIR reference, so it loses sharpness but stays content-faithful (\cref{fig:supp-qual-1-vttg}), whereas a false negative leaves the output unchanged.} Additionally, our evaluation is currently limited to English text, and its generalization to other scripts remains to be verified. \rev{The components themselves are not English-specific, as PaddleOCR and Qwen3-VL support multiple languages, so extending to other scripts mainly depends on text-aware restorers and benchmarks for those scripts. Curved, stylized, and handwritten text depend on what the text localizer detects; our test sets already contain cursive text (\cref{fig:supp-qual-1-font}) and stylized signage (\cref{fig:supp-qual-1-failure}).}

Future research will focus on end-to-end training of the guidance mechanism to improve efficiency and reliability. \rev{Hallucinated-text detection on intermediate diffusion outputs is itself a new problem with no training data, benchmark, or prior baseline; \cref{tab:vlm_eval_summary} is its first quantitative evaluation, and a detector trained for this task is a natural next step. OCR-specialized VLMs could serve as both the confidence source for \stcfg and the mask predictor for \ttg once they emit calibrated per-word confidences and follow region-level verification instructions. For on-device use, \our can run offline as a teacher: it produces hallucination-suppressed pseudo-ground-truth for real-world low-quality inputs where no clean image exists, so a lightweight on-device model can be trained on them and the inference cost is incurred once per training image rather than at deployment.} We also plan to extend our approach to video restoration and other specialized hallucination domains, such as facial reconstruction.

In terms of broader social impact, our method is focused on the shortcomings and weaknesses of existing generative restoration and super-resolution models, specifically for text in images.
This could have great positive impact, in that systems utilizing our hallucination mitigation techniques, should be more trustworthy when restoring text. Our outputs are more accurate when supported by the input, and we generate blurry-but-faithful results when insufficient evidence is present. 
For instance, for users who wish to read faraway text through a camera app, this should hopefully improve trust and accessibility, while reducing misinformation due to hallucinated outputs.
On the other hand, one potential negative impact is, ironically, too much trust in restored outputs.
If users are used to the system working, they may be less on guard against failures. In addition, like any generative system, our method may still produce outputs that look realistic yet are incorrect (\eg, misleading users).

\section{Additional Details on the Method}
We provide the complete details of our method in \cref{alg:full_pipeline}.
\subsection{Why Alter CFG, Not Direct Scaling}
An alternative would be to scale the full conditional prediction $\epsilon^{\text{cond}}$ directly by a spatial map.
We found this fundamentally flawed for two reasons.
First, scaling the velocity prediction by a factor less than 1 causes under-denoising in those regions, leading to noisy artifacts rather than simply reduced text emphasis.
Second, the text conditioning signal is entangled with all other information in $\epsilon^{\text{cond}}$ and cannot be isolated by direct scaling.
In contrast, the CFG delta $(\epscond - \epsuncond)$ isolates the \emph{effect} of conditioning: scaling it spatially modulates how strongly the condition influences each region without disrupting the base denoising dynamics. %

\begin{algorithm}
\caption{Denoising with \stcfg and \ttg} \label{alg:full_pipeline}
\begin{algorithmic}[1]
\STATE \textbf{Input:} Noisy latent $z_T$, denoising model $\epsilon_\theta$, OCR detector, VLM, SwinIR reference $\zref$ \\
\STATE \textbf{Hyperparameters:} $s_{\text{text}}, s_{\text{base}}, \tau, k_{\text{blur}}, t^*, \lambda$ \\
\FOR{ $t = T$ to $1$} 
    \STATE Compute $\epscond, \epsuncond \leftarrow \epsilon_\theta(\zt, t)$\\
        \STATE Use OCR outputs from previous ($t+1$)-th step: $\{P_j\}$, $\{c_j\}$ \\
        \STATE Build guidance map $\smap$ via Eq.~\eqref{eq:guidance_map}\\
    \STATE $\hat{\epsilon} \leftarrow \epsuncond + S \odot (\epscond - \epsuncond)$ \hfill $\triangleright$ \textit{\stcfg}\\
    \STATE $\bar{z}_{t-1} \leftarrow \mathcal{P}_{t\rightarrow t-1}(\zt, \hat{\epsilon}, t)$ \\
    \STATE $\zpred \leftarrow \mathcal{P}_{t\rightarrow 0}(\zt, \hat{\epsilon}, t)$ \\
    \STATE Run OCR on $\bar{z}_{t-1}$ or $\zpred$ $\rightarrow$ Obtain polygons $\{P_j\}$, confidences $\{c_j\}$ \\
    \IF{$t \in T_C$} 
        \IF{$t \in T^*$} 
            \STATE Decode $\zpred$ with polygon overlays; query VLM for distorted regions  \hfill $\triangleright$ \textit{\ttg}\\
            \STATE Build mask $M_{\text{distorted}}$ via Eq.~\eqref{eq:mask}\\
        \ELSE 
            \STATE Reuse previous $M_{\text{distorted}}$
        \ENDIF
        \STATE $\mathcal{L} \leftarrow \| M_{\text{distorted}} \odot (\zpred - \zref)\|_2^2 \,/\, |M_{\text{distorted}}|$ \\
        \STATE $\ztm \leftarrow \bar{z}_{t-1} - \lambda C_t \hat{\nabla}_{\zpred}\mathcal{L}$\\
    \ELSE 
        \STATE $\ztm \leftarrow \bar{z}_{t-1}$ \\
    \ENDIF
\ENDFOR
\STATE \textbf{Output:} $z_0$
\end{algorithmic}
\end{algorithm}

\subsection{Complementarity of \stcfg and \ttg}
\label{sec:complementarity}

\stcfg and \ttg address orthogonal failure modes through different mechanisms at different pipeline stages (a detailed breakdown is provided in \cref{tab:complementarity}) :
\stcfg improves recall by concentrating guidance on text regions, producing sharper and more detectable text.
It does not directly address precision because sharper wrong text is still wrong.
\ttg improves precision by replacing hallucinated regions with faithful structure, reducing false positives.
Its recall cost is small because only VLM-flagged regions are modified, and the remaining denoising steps can recover legibility.
When combined, both metrics improve: \stcfg ensures text regions receive sufficient guidance throughout denoising, while \ttg corrects any hallucinations that still emerge. 

\begin{table}[h]
    \centering
    \small
    \caption{Complementarity of \stcfg and \ttg. They address different failure modes via different mechanisms and combine without interference.}
    \label{tab:complementarity}
    \begin{tabular}{@{}lcccc@{}}
        \toprule
        & \textbf{Operates on} & \textbf{Mechanism} & \textbf{OCR-P} & \textbf{OCR-R} \\
        \midrule
        \stcfg & Noise prediction & Spatial CFG modulation & Neutral & $\uparrow$ \\
        \ttg   & Latent $\zt$ & Gradient correction & $\uparrow$ & Slight $\downarrow$ \\
        Both   & --- & --- & $\uparrow$ & $\uparrow$ \\
        \bottomrule
    \end{tabular}
\end{table}

\subsection{Generalization via Off-the-Shelf OCR}
\label{sec:generalization}

The formulations of \stcfg and \ttg require only: (i)~text polygon locations, (ii)~recognized text, and (iii)~confidence scores.
In models with a built-in text spotter (\eg, UniT's TSM), these are directly available.
For generic backbones without text awareness, we can replace the TSM with PaddleOCR~\cite{cui2025paddleocr}, an off-the-shelf OCR system that provides detection polygons, recognition strings, and confidence scores.

This plug-and-play design enables applying our approach to any diffusion restoration model that exposes the standard CFG interface (\ie, separate conditional and unconditional noise predictions) and allows latent-space gradient computation (See \cref{alg:full_pipeline}).

\section{Additional Details on Inference} \label{sec:exp_setup_supp}
Here we add the details about how to incorporate our approach into UniT~\cite{kim2025unified} and TeReDiff~\cite{min2025tair}.

All experiments are run on a node with 8$\times$ NVIDIA H100 80\,GB GPUs, whereas the timing results in \cref{tab:timing} are measured on a single NVIDIA RTX 6000 Ada GPU averaged over 10 images. For the full evaluation sets (847 images for Real-Text, 1,000 images for SA-Text-Test), images are partitioned into 8 equal shards and each shard is processed independently on one GPU, with results aggregated afterwards. All model components (\ie, VAE, DiT, TSM, VLM) operate in FP16 mixed precision.
Under the default \our configuration (\stcfg$+$\ttg), the full Real-Text evaluation completes in approximately 30 minutes. 

UniT~\cite{kim2025unified} is an SD3-based~\cite{esser2024scaling} DiT that restores low-quality images while conditioning on both the low-resolution (LR) input and a text prompt describing detected scene text.
The model uses a built-in text spotting module (TSM) based on TESTR~\cite{Zhang_2022_CVPR} to detect text polygons, recognize text strings, and compute per-character confidence scores.
By default, UniT uses Qwen2.5-VL-7B-Instruct~\cite{bai2025qwen2} to extract the initial text prompt from the LR image.
Our method replaces this with Qwen3-VL-8B-Instruct~\cite{yang2025qwen3} for initial prompt extraction and additionally uses the same model for \ttg distortion assessment. In addition, we have removed the VLM self-correction step in UniT.

UniT uses a rectified-flow with Euler discretization~\cite{euler1845institutionum} with $T{=}40$ denoising steps. We apply \ttg over denoising steps 10 to 40 and reuse the VLM distortion mask for ten steps before recomputing to reduce the computational overhead as detailed in \cref{tab:timing} and the sensitivity analysis in \cref{tab:hp_reuse_mask}. 

TeReDiff~\cite{min2025tair} is a diffusion model based on SD2.1 that employs a spaced sampler with $T$=50 denoising steps. We apply \ttg between time steps 10 and 50. Similar to UniT, the VLM distortion mask is reused for ten steps. The model also has a built-in TSM capable of outputting polygons, text recognition results, and confidence scores. While prompts are extracted by the TSM from intermediate diffusion outputs by default, we replace this process with Qwen3-VL-8B-Instruct~\cite{yang2025qwen3} to achieve superior performance. Because the prompts are extracted offline in a single pass, the additional computational overhead is minimal. $s_{text}=1.5$ and $s_{base}=1.0$ are set in TeReDiff + \our. 

For the PaddleOCR variant (\our\textsuperscript{\textdagger}), we replace UniT's TSM with off-the-shelf PaddleOCR (PP-OCRv5)~\cite{cui2025paddleocr}.
At each denoising step, we decode $\zpred$ to pixel space via the VAE decoder, and run PaddleOCR's detection and recognition pipeline.
PaddleOCR returns polygons, recognized text strings, and per-character confidence scores; we use these directly in place of the TSM outputs for both \stcfg guidance map construction and \ttg mask construction. Note that PaddleOCR returns polygons with four control points as opposed to TSM which returns sixteen.

\section{Additional Results}

\subsection{Ablation Study with TeReDiff}
{
\setlength{\tabcolsep}{0.04in}
\fontsize{9}{10}\selectfont
\aboverulesep = 0mm
\belowrulesep = 0mm %
\begin{table*}[t]
    \centering
    \caption{\textbf{Ablation studies with TeReDiff on Real-Text dataset}. We investigate the impact of different components in our design.} %
    \begin{adjustbox}{max width=\linewidth}
    \begin{tabular}{@{}lrrrrcrrrcrrr@{}}
    \toprule
      & \multicolumn{4}{c}{FR-IQA} & \phantom{abc}& \multicolumn{3}{c}{NR-IQA} & \phantom{abc} & \multicolumn{3}{c}{Recognition}\\
      \cmidrule{2-5} \cmidrule{7-9} \cmidrule{11-13}
       & PSNR $\uparrow$ & SSIM $\uparrow$ & LPIPS $\downarrow$ & DISTS $\downarrow$ && MUSIQ $\uparrow$ & CLIPIQA $\uparrow$ & QAlign $\uparrow$ &&  OCR-P $\uparrow$ & OCR-R $\uparrow$ & OCR-F1 $\uparrow$  \\\hline %
      
      TeReDiff \cite{min2025tair} & 24.99 & 0.810 & 0.285 & 0.238 && 62.14 & 0.647 & 3.558 && 55.96 & 42.49 & 48.30 \\
      + Qwen3-VL  & 24.77 & 0.810 & 0.283 & 0.239 && 63.12 & 0.646 & 3.598 && 61.21 & 44.53 & 51.56 \\
      + Qwen3-VL + \stcfg & 24.73 & 0.810 & 0.283 & 0.239 && 63.16 & 0.646 & 3.601 && 61.19 & 44.91 & 51.80 \\
      + Qwen3-VL + \ttg  & \rev{25.10} & \rev{0.819} & \rev{0.274} & 0.233 && \rev{60.93} & 0.609 & \rev{3.396} && \rev{67.70} & \rev{42.22} & \rev{52.01} \\
      \rowcolor{pink!25}+ Qwen3-VL + \stcfg + \ttg  & 25.07  & \rev{0.819} & \rev{0.276} & 0.234 && \rev{61.36} & \rev{0.614} & \rev{3.416} && \rev{69.14} & 
     \rev{42.60} & \rev{52.72}\\

      \bottomrule   
    \end{tabular}

    \end{adjustbox}
    \vspace{-0.8em}

    \label{tab:ablation_tair}
\end{table*}
}

In addition to the ablation studies in \cref{sec:experiments}, we perform further evaluations using the TeReDiff model on the Real-Text dataset (\cref{tab:ablation_tair}). We analyze the individual and combined contributions of Qwen3-based initial prompt extraction, \stcfg, and \ttg. As shown in \cref{tab:ablation_tair}, the integration of Qwen3 yields significant improvements. Furthermore, both \stcfg and \ttg independently enhance performance, with the combination of all three components achieving the best overall results. The final model improves OCR-P by \rev{13} points and OCR-F1 by approximately \rev{4} points, without compromising overall image quality.

\rev{
\subsection{Guidance-Map Ablation}
\label{sec:guidance_map_ablation}
All variants share \cref{eq:stcfg} and differ only in the map $\smap$.
TB CFG (Text-Background CFG, \cref{sec:finding2}) sets $c_j{=}1$ for every detected word in \cref{eq:guidance_map}, so text polygons receive $s_\text{text}$ and the background $s_\text{base}{=}1.0$, the plain conditional prediction.
The STCFG-style map follows SRSR~\cite{chen2025srsr}, with our text polygons in place of its segmentation masks: it is TB CFG with $s_\text{base}{=}0$, so the background receives the unconditional prediction and is restored from the LR input alone.
\cref{tab:cfg_variant} compares the three with \ttg on.
\stcfg gives the best OCR-P and OCR-F1.
TB CFG has the highest recall (47.23 vs.\ 47.01 for \stcfg): it applies the full $s_\text{text}$ to every detected word, including low-confidence ones. While it ``recovers'' more text, it often renders hallucinations, which lowers precision by 1.68 points relative to \stcfg (71.07 vs.\ 72.75).
\stcfg weakens guidance where OCR confidence is low, so these committed hallucinations are suppressed during denoising.
The same pattern holds without \ttg in \cref{tab:ablation_v2} (SA-Text-Test level 2): $+3.79$ OCR-P and $-0.45$ OCR-R for \stcfg over TB CFG. For text hallucination, we argue that sharp hallucinations of fake text or text-like image content is more offensive to users than blurred or ``lost'' text, suggesting that the precision boost is a good tradeoff.
The STCFG-style map, which zeroes the background instead, changes little relative to TB CFG ($+0.56$ OCR-P, $-0.06$ OCR-R), so the confidence term accounts for most of the difference between the variants.
}

\begin{table}[h]
\centering
\footnotesize
\caption{\rev{Guidance-map variants on Real-Text, each with \ttg. Our default configuration is highlighted in \textcolor{orange}{orange}.}}
\label{tab:cfg_variant}
\begin{tabular}{@{}lccc@{}}
\toprule
Guidance Map & {OCR-P $\uparrow$} & {OCR-R $\uparrow$ }& {OCR-F1 $\uparrow$ } \\
\midrule
STCFG-style~\cite{chen2025srsr} & 71.63 & 47.17 & 56.88 \\
TB CFG & 71.07 & 47.23 & 56.75 \\
\rowcolor{orange!17}\stcfg & 72.75 & 47.01 & 57.11 \\
\bottomrule
\end{tabular}
\end{table}

\subsection{Inference Cost Analysis} \label{sec:runtime}

We \rev{break down the} inference cost of our pipeline in \cref{tab:timing}. Inference time is measured on a single NVIDIA RTX 6000 Ada GPU, averaged over 10 images.

\stcfg requires two forward passes per denoising step, adding consistent but modest overhead.
\ttg additionally invokes the VLM at each active step, which is expensive when run naively at every step.
To reduce this cost, we reuse the VLM distortion mask for $K{=}10$ consecutive steps, calling the VLM only every $K$ steps instead of every step.

Applying \stcfg+\ttg with per-step VLM calls takes $14.68 \pm 2.85$\,s with high variance from VLM latency. 
Recomputing the mask every $K{=}10$ steps reduces this to $10.37 \pm 0.28$\,s and eliminates the variance.  \rev{Of the +3.78\,s overhead over UniT (10.37 vs.\ 6.59\,s), +3.39\,s comes from the second \stcfg branch and only +0.35\,s from \ttg at $K{=}10$ (6.94 vs.\ 6.59\,s), about 5\% of the total run time.
We attribute the small overhead of \ttg to two reasons: VLM calls are amortized across $K{=}10$ steps, and the gradient update itself is inexpensive.

\our targets server-side, quality-critical applications such as document and receipt archival, accessibility services, and cloud photo pipelines, where a 3.8\,s overhead for factual text is acceptable; all costs are reported on server-class hardware.
Within this setting, $K$ is the main cost-quality trade-off parameter: $K{=}1$ gives the best OCR-F1 (\cref{tab:hp_reuse_mask}) at 14.68\,s, while our default $K{=}10$ retains most of the gain at 10.37\,s.
For settings where a VLM is unavailable, the TSM-confidence threshold (\cref{tab:judge_alt}) replaces the VLM entirely and removes the \ttg VLM cost, at 57.04 OCR-F1 on Real-Text with per-step masks, 0.52 below the VLM judge at the same setting.
We recommend the VLM when quality is the priority and the confidence threshold when efficiency is.}

\begin{table}[h]
    \centering
    \small
    \caption{Per-image inference time (s) measured on a NVIDIA RTX 6000 Ada GPU, averaged over 10 images. $K$ is the number of steps between VLM queries: the distortion mask is computed once and reused for $K$ consecutive denoising steps before being recomputed. Our configuration is highlighted in \textcolor{orange}{orange}.}
    \label{tab:timing}
    \begin{tabular}{@{}lr@{}}
        \toprule
        \textbf{Configuration} & \textbf{Time (s)} \\
        \midrule
        UniT~\cite{kim2025unified}                                              & $6.59 \pm 0.13$ \\
        \quad+ \stcfg                                                & $9.98 \pm 0.12$ \\
        \quad+ \ttg, $K{=}1$                                                   & $11.23 \pm 2.88$ \\
        \quad+ \ttg, $K{=}10$                                                   & $6.94 \pm 0.30$ \\
        \quad+ \stcfg + \ttg, $K{=}1$                                        & $14.68 \pm 2.85$ \\
        \rowcolor{orange!17}\quad+ \stcfg + \ttg, $K{=}10$             & $10.37 \pm 0.28$ \\
        \bottomrule
    \end{tabular}
\end{table}

\subsection{Analysis of PaddleOCR Recognition Confidence}
\label{sec:supp-paddleocr-conf}
PaddleOCR~\cite{cui2025paddleocr} is an off-the-shelf text detection and recognition pipeline, trained on large corpus of digital and scanned texts. Unlike TSM in UniT~\cite{kim2025unified} and TeReDiff~\cite{min2025tair}, PaddleOCR was not trained on intermediate diffusion outputs, potentially hindering its detection and recognition capability as a result. Our analysis, see \cref{fig:profiling_paddleocr}, shows good correlations between its minimum per-character recognition confidence against word-level correctness and edit similarity (computed as 1 - normalized Levenshtein distance~\cite{levenshtein1966binary}), with a bit higher variance in low confidence regions comparing with TSM, see \cref{fig:confidence}.

\subsection{Full Results on SA-Text-Test with Alternative OCR Models}
We report full results on all degradation levels on SA-Text-Test in \cref{tab:syn-text-3deg-supp}. We additionally report results (denoted by $\dagger$) for our method with TSM replaced with off-the-shelf OCR model - PaddleOCR~\cite{cui2025paddleocr}, decoupling restoration process from text spotting models. Our method shows competitive performance with off-the-shelf OCR model, thus can be readily integrated with other diffusion-based image restoration models to improve their text quality and fidelity. 

{
\setlength{\tabcolsep}{0.04in}
\fontsize{9}{10}\selectfont
\aboverulesep = 0mm
\belowrulesep = 0mm %
\begin{table*}[t]
    \centering
    \caption{
    \textbf{SR Results on SA-Text-Test Set.}
        We evaluate on the commonly used IQA metrics and the end-to-end recognition metrics. We divide results into base SR models and our adapted models, as denoted by \textbf{+\our (ours)}. Our method increases recognition precision (OCR-P) and recognition F1 (OCR-F1) while maintaining the perceptual quality. \textsuperscript{\textdagger} denotes replacing UniT's TSM with PaddleOCR. %
    }
    \begin{adjustbox}{max width=\linewidth}
    \begin{tabular}{@{}llS[table-format=2.2]S[table-format=1.3]S[table-format=1.3]S[table-format=1.3]cS[table-format=2.2]S[table-format=1.3]S[table-format=1.3]cS[table-format=2.2]S[table-format=2.2]S[table-format=2.2]@{}}
    \toprule
      && \multicolumn{4}{c}{FR-IQA} & \phantom{abc}& \multicolumn{3}{c}{NR-IQA} & \phantom{abc} & \multicolumn{3}{c}{Recognition}\\
      \cmidrule{3-6} \cmidrule{8-10} \cmidrule{12-14}
       && {PSNR $\uparrow$} & {SSIM $\uparrow$} & {LPIPS $\downarrow$} & {DISTS $\downarrow$} && {MUSIQ $\uparrow$} & {CLIPIQA $\uparrow$} & {QAlign $\uparrow$} &&  {OCR-P $\uparrow$} & {OCR-R $\uparrow$ }& {OCR-F1 $\uparrow$ } \\\hline
      \multirow{14}{*}{Level1} 
      & Bicubic & 23.99 & 0.681 & 0.571 & 0.276 && 29.85 & 0.492 & 1.638 && 61.37 & 16.64 & 26.18 \\
      & Swin2SR \cite{conde2022swin2sr} & 24.09 & 0.729 & 0.345 & 0.239 && 57.92 & 0.328 & 3.020 && 53.59 & 16.91 & 25.71 \\
      & Real-ESRGAN \cite{wang2021realesrgan} & 22.65 & 0.690 & 0.235 & 0.170 && 69.76 & 0.567 & 3.857 && 45.40 & 16.32 & 24.01 \\
      & StableSR \cite{wang2024exploiting} & 22.08 & 0.646 & 0.235 & 0.167 && 71.87 & 0.680 & 3.972 && 38.65 & 18.45 & 24.98 \\
      & PASD \cite{yang2024pasd} & 22.61 & 0.653 & 0.264 & 0.167 && 72.06 & 0.649 & 4.211 && 39.71 & 20.81 & 27.31 \\
      & SeeSR \cite{wu2024seesr} & 22.71 & 0.669 & 0.232 & 0.165 && 73.85 & 0.692 & 4.493 && 35.54 & 19.27 & 24.99 \\
      & FaithDiff~\cite{chen2025faithdiff} & 22.82 & 0.655 & 0.222 & 0.162 && 73.76 & 0.650 & 4.244 && 39.50 & 22.17 & 28.40 \\
      & DiT4SR~\cite{duan2025dit4sr} & 21.14 & 0.619 & 0.267 & 0.178 && 73.01 & 0.662 & 4.049 && 40.47 & 24.16 & 30.26 \\

      & PiSA-SR \cite{sun2024pisasr} & 22.89 & 0.679 & 0.207 & 0.152 && 73.70 & 0.683 & 4.294 && 39.30 & 21.89 & 28.12 \\

      & SUPIR \cite{yu2024scaling} & 21.41 & 0.576 & 0.310 & 0.193 && 71.87 & 0.750 & 4.411 && 29.90 & 21.71 & 25.16 \\
    
      \rowcolor{pink!25}& TeReDiff \cite{min2025tair} & \textbf{22.44} & \textbf{0.661} & \textbf{0.215} & \textbf{0.146} && \textbf{72.33} & \textbf{0.698} & \textbf{4.376} && 38.26 & 22.39 & 28.25 \\
      \rowcolor{pink!25}& \quad\textbf{+\our (ours)} & 22.37 & \rev{0.658} & \rev{0.223} & 0.151 && \rev{71.40} & \rev{0.671} & \rev{4.240} && \textbf{\rev{55.89}} & \textbf{\rev{23.66}} & \textbf{\rev{33.25}} \\
       \rowcolor{orange!17}& UniT \cite{kim2025unified} & 21.67 & 0.593 & 0.257 & 0.174 && \textbf{70.78} & \textbf{0.706} & \textbf{4.042} && 48.58 & 24.75 & 32.79 \\
    \rowcolor{orange!17}&\quad\textbf{+\our\textsuperscript{\textdagger} (ours)} & 21.77 & \textbf{0.597} & \textbf{0.256} & \textbf{0.172} && 70.41 & 0.698 & 4.004 && 53.51 & \textbf{27.97} & 36.74 \\

       \rowcolor{orange!17}& \quad\textbf{+\our (ours)} & \textbf{21.80} & \textbf{0.597} & 0.257 & \textbf{0.172} && 70.19 & 0.697 & 3.979 && \textbf{56.34} & 27.61 & \textbf{37.06} \\

    \hline\noalign{\vskip 0.5ex}

      \multirow{14}{*}{Level2}
      &Bicubic & 23.75 & 0.642 & 0.675 & 0.307 && 24.66 & 0.407 & 1.370 && 54.90 & 12.19 & 19.96 \\
      &Swin2SR \cite{conde2022swin2sr} & 24.11 & 0.708 & 0.387 & 0.258 && 55.09 & 0.322 & 2.880 && 49.32 & 13.24 & 20.87 \\
      &Real-ESRGAN \cite{wang2021realesrgan} & 22.73 & 0.676 & 0.257 & 0.182 && 70.13 & 0.577 & 3.901 && 39.81 & 13.19 & 19.82 \\
      &StableSR \cite{wang2024exploiting} & 22.09 & 0.621 & 0.263 & 0.177 && 71.50 & 0.685 & 3.917 && 34.25 & 15.87 & 21.69 \\
      &PASD \cite{yang2024pasd} & 22.44 & 0.635 & 0.295 & 0.177 && 71.70 & 0.642 & 4.176 && 35.05 & 17.86 & 23.66  \\
      &SeeSR \cite{wu2024seesr} & 22.62 & 0.652 & 0.257 & 0.173 && 73.85 & 0.688 & 4.464 && 32.58 & 17.00 & 22.34 \\
      &FaithDiff~\cite{chen2025faithdiff} & 22.63 & 0.633 & 0.253 & 0.172 && 73.85 & 0.649 & 4.213 && 36.68 & 19.72 & 25.65 \\
      &DiT4SR~\cite{duan2025dit4sr} & 20.98 & 0.602 & 0.291 & 0.185 && 73.05 & 0.657 & 4.035 && 35.64 & 21.21 & 26.60 \\

      &PiSA-SR \cite{sun2024pisasr} & 23.02 & 0.667 & 0.227 & 0.161 && 73.36 & 0.673 &4.265 && 34.33 & 18.22 & 23.81 \\
      
      &SUPIR \cite{yu2024scaling} & 21.21 & 0.551 & 0.344 & 0.202 && 71.34 &0.744 & 4.372 && 24.81 & 17.72 & 20.68 \\

      \rowcolor{pink!25}&TeReDiff \cite{min2025tair} & \textbf{22.37} & \textbf{0.649} & \textbf{0.234} & \textbf{0.153} && \textbf{72.48} & \textbf{0.703} & \textbf{4.390} && 35.70 & \rev{\textbf{21.17}} & 26.58 \\
     \rowcolor{pink!25} &\quad\textbf{+\our (ours)} & \rev{22.28} & \rev{0.647} & \rev{0.244} & 0.159 && \rev{71.09} & \rev{0.671} & \rev{4.195} && \textbf{\rev{52.77}} & \textbf{\rev{21.17}} & \textbf{\rev{30.22}}  \\

    \rowcolor{orange!17}& UniT~\cite{kim2025unified} & 21.62 & 0.572 & \textbf{0.285} & 0.184 && \textbf{70.15} & \textbf{0.706} & \textbf{3.982} && 47.08 & 22.62 & 30.56 \\
    \rowcolor{orange!17}&\quad\textbf{+\our\textsuperscript{\textdagger} (ours)} & 21.72 & \textbf{0.576} & \textbf{0.285} & \textbf{0.182} && 69.80 & 0.698 & 3.951 && 50.85 & 24.52 & 33.09 \\
    \rowcolor{orange!17}&\quad\textbf{+\our (ours)} & \textbf{21.76} & \textbf{0.576} & \textbf{0.285} & \textbf{0.182} && 69.51 & 0.697 & 3.915 && \textbf{54.09} & \textbf{24.89} & \textbf{34.09} \\

     \hline\noalign{\vskip 0.5ex}
     \multirow{14}{*}{Level3} 
      & Bicubic & 22.34 & 0.575 & 0.801 & 0.364 && 18.38 & 0.310 & 1.098 && 49.21 & 7.07 & 12.37 \\
      & Swin2SR \cite{conde2022swin2sr} & 23.15 & 0.664 & 0.464 & 0.295 && 46.72 & 0.294 & 2.465 && 43.26 & 7.71 & 13.08 \\
      & Real-ESRGAN \cite{wang2021realesrgan} & 21.86 & 0.632 & 0.321 & 0.217 && 69.21 & 0.595 & 3.806 && 34.10 & 8.07 & 13.05 \\
      & StableSR \cite{wang2024exploiting} & 21.20 & 0.540 & 0.369 & 0.224 && 67.26 & 0.662 & 3.538 && 27.09 & 10.15 & 14.77 \\
      & PASD \cite{yang2024pasd} & 21.34 & 0.589 & 0.376 & 0.206 && 68.80 & 0.597 & 3.944 && 26.60 & 12.42 & 16.93 \\
      & SeeSR \cite{wu2024seesr} & 21.38 & 0.599 & 0.319 & 0.195 && 73.75 & 0.688 & 4.403 && 24.45 & 12.19 & 16.27 \\
      & FaithDiff~\cite{chen2025faithdiff} & 21.30 & 0.566 & 0.327 & 0.198 && 73.66 & 0.645 & 4.129 && 24.98 & 12.74 & 16.87 \\
      & DiT4SR~\cite{duan2025dit4sr} & 19.89 & 0.552 & 0.348 & 0.203 && 73.10 & 0.655 & 3.987 && 27.04 & 13.96 & 18.42 \\

      & PiSA-SR \cite{sun2024pisasr} & 22.09 & 0.615 & 0.289 & 0.192 && 71.83 & 0.653 & 4.048 && 27.10 & 11.56 & 16.21 \\

      & SUPIR \cite{yu2024scaling} & 20.42 & 0.495 &0.438 & 0.239 && 67.98 & 0.713 &4.085 && 18.54 & 11.20 & 13.96 \\
    
      \rowcolor{pink!25}& TeReDiff \cite{min2025tair} & 21.26 & 0.604 & \textbf{0.284} & \textbf{0.171} && \textbf{72.17} & \textbf{0.704} & \textbf{4.362} && 28.18 & \rev{\textbf{15.28}} & 19.81 \\
      \rowcolor{pink!25}& \quad\textbf{+\our (ours)} & \textbf{\rev{21.30}} & \textbf{\rev{0.605}} & \rev{0.297} & \rev{0.177} && \rev{70.34} & 0.673 & \rev{4.093} && \textbf{\rev{47.67}} & \textbf{\rev{15.28}} & \textbf{\rev{23.14}} \\

      \rowcolor{orange!17}& UniT \cite{kim2025unified} & 20.57 & 0.515 & 0.357 & 0.211 && \textbf{69.26} & \textbf{0.703} & \textbf{3.811} && 40.84 & 15.87 & 22.85 \\
    \rowcolor{orange!17}&\quad\textbf{+\our\textsuperscript{\textdagger} (ours)} & 20.64 & \textbf{0.519} & \textbf{0.355} & \textbf{0.208} && 69.05 & 0.697 & 3.795 && 43.89 & 17.27 & 24.79 \\
      \rowcolor{orange!17}& \quad\textbf{+\our (ours)} & \textbf{20.67} & 0.518 & 0.356 & 0.209 && 68.75 & 0.697 & 3.769 && \textbf{46.72} & \textbf{17.41} & \textbf{25.36} \\

      \bottomrule   
    \end{tabular}
    \end{adjustbox}
    \vspace{-0.8em}

    \label{tab:syn-text-3deg-supp}
\end{table*}
}

\subsection{Hyperparameter Sensitivity Analysis}
We ablate four key hyperparameters as summarized in \cref{tab:hparam_sensitivity}.
All experiments use the Real-Text dataset with the full \stcfg+\ttg configuration, varying one parameter at a time while holding the others fixed at their defaults ($s_\text{base}{=}1.0$, $s_\text{text}{=}7.5$, $t^*{=}10$, mask recomputed every $K{=}10$ steps).

\paragraph{VLM mask recomputation frequency.}
Rather than invoking the VLM at every denoising step, we recompute the distortion mask every $K$ steps and reuse it in between. \cref{tab:hp_reuse_mask} shows that $K{=}1$ (per-step VLM) achieves the highest OCR-F1 of 57.56, whereas our default configuration of $K{=}10$ retains 57.11 while reducing VLM calls by 10$\times$. 
Larger intervals ($K{=}20$) incur slightly larger drops.

\paragraph{\ttg starting step $t^*$.}
\cref{tab:hp_ttg_start} varies the denoising step at which \ttg begins.
\rev{Starting at $t^*{=}10$ yields the OCR-F1 of 57.11.}
Starting earlier ($t^*{=}5$) gives slightly lower results: at that stage the image is under-formed, making VLM distortion judgments less reliable.
Starting later ($t^*{=}20$ or $30$) leaves fewer remaining steps for the MSE correction to accumulate, gradually eroding quality.
\rev{Generally, r}esults are relatively stable \rev{across all starting steps.}%

\paragraph{\stcfg guidance weights ($s_\text{base}$, $s_\text{text}$).}
\cref{tab:hp_stcfg_weight} sweeps two values of each weight.
Increasing $s_\text{text}$ from 5 to 7.5 consistently improves both OCR precision and recall regardless of $s_\text{base}$, as stronger text-region guidance concentrates the denoising effort on text areas.
Lowering $s_\text{base}$ from 3.5 to 1.0 further improves results, especially precision: with $s_\text{base}{=}3.5$ the background still receives strong CFG conditioning, which competes with the elevated text-region signal and limits precision gains.

\begin{table*}[t]
\centering
\caption{Hyperparameter sensitivity analysis. Each sub-table varies one hyperparameter while keeping others fixed at default values. \rev{Our} default configuration \rev{is} highlighted in \textcolor{orange}{orange}.}
\label{tab:hparam_sensitivity}

\begin{subtable}[t]{0.48\textwidth}
\centering
\caption{Compute VLM mask every $K$ steps}
\label{tab:hp_reuse_mask}
\begin{tabular}{lccc}
\toprule
$K$ & {OCR-P $\uparrow$} & {OCR-R $\uparrow$ }& {OCR-F1 $\uparrow$ } \\
\midrule
1 & 73.70 & 47.23 & 57.56 \\
5 & 72.22 & 46.90 & 56.87\\
\rowcolor{orange!17}10 & 72.75 & 47.01 & 57.11 \\
20 & 72.51 & 46.74 & 56.84 \\
\bottomrule
\end{tabular}
\end{subtable}
\hfill
\begin{subtable}[t]{0.48\textwidth}
\centering
\caption{\ttg Starting Step $t^*$}
\label{tab:hp_ttg_start}
\begin{tabular}{lccc}
\toprule
$t^*$ & {OCR-P $\uparrow$} & {OCR-R $\uparrow$ }& {OCR-F1 $\uparrow$ } \\
\midrule
5 & 72.37 & 46.69 & 56.76 \\
\rowcolor{orange!17}10 & 72.75 & 47.01 & 57.11 \\
20 & 72.37 & 46.69 & 56.76 \\
30 & 72.19 & 46.69 & 56.70 \\
\bottomrule
\end{tabular}
\end{subtable}

\vspace{1em}

\begin{subtable}[t]{0.54\textwidth}
\centering
\caption{\stcfg Weights}
\label{tab:hp_stcfg_weight}
\begin{tabular}{llccc}
\toprule
$s_\text{base}$ & $s_\text{text}$ & {OCR-P $\uparrow$} & {OCR-R $\uparrow$ }& {OCR-F1 $\uparrow$ } \\
\midrule
1 & 5 & 71.68 & 45.93 & 55.99\\
\rowcolor{orange!17}1 & 7.5 & 72.75 & 47.01 & 57.11 \\
3.5 & 5 & 69.56 & 46.63 & 55.83 \\
3.5 & 7.5 & 69.80 & 46.80 & 56.03 \\
\bottomrule
\end{tabular}
\end{subtable}

\end{table*}

\subsection{\ttg-Mask Feedback to \stcfg}
\label{sec:ttg_mask_stcfg}

Standard \stcfg applies elevated guidance $s_\text{text}$ to all OCR-detected text regions, regardless of whether the VLM has identified them as hallucinated.
A natural question is whether suppressing this elevated guidance in VLM-flagged distorted regions would improve results.
We test this by routing the \ttg distortion mask back into \stcfg. Any OCR-detected polygon with an overlap fraction of over $0.5$ with the $M_\text{distorted}$ mask in the previous step receives background scale $s_\text{base}$ instead of $s_\text{text}$ in the \stcfg guidance map.

\cref{tab:ttg_mask_stcfg} shows that this coupling hurts performance: OCR-F1 drops from 57.11 to 55.89, notably due to the decline in OCR recall.
This highlights the distinct roles of the two main components in \our.
\stcfg acts as a \emph{generative} signal: by amplifying the text-conditioning in detected text regions, it pushes the diffusion model to synthesize more legible, well-formed characters, which directly improves recall as more words get rendered readably and detected by the OCR evaluator.
\ttg acts as a \emph{fidelity} signal: it pulls hallucinated regions toward the SwinIR reference, reducing false positives and thereby improving precision.
When we suppress \stcfg in VLM-flagged regions, those regions lose the generative boost.
Precision is largely unaffected because \ttg still applies its MSE correction, keeping hallucination rates stable.
This confirms the orthogonality argument from \cref{sec:complementarity}: \stcfg and \ttg solve different sub-problems and should operate independently.

\begin{table}[h]
    \centering
    \small
    \caption{Effect of routing the \ttg distortion mask into \stcfg to suppress elevated guidance in VLM-flagged regions. All settings fixed at defaults ($s_\text{base}{=}1.0$, $s_\text{text}{=}7.5$, $K{=}10$). Our default configuration is highlighted in \textcolor{orange}{orange}.}
    \label{tab:ttg_mask_stcfg}
    \begin{tabular}{@{}lccc@{}}
        \toprule
        Configuration & OCR-P $\uparrow$ & OCR-R $\uparrow$ & OCR-F1 $\uparrow$ \\
        \midrule
        \rowcolor{orange!17}\stcfg + \ttg (default) & \textbf{72.75} & \textbf{47.01} & \textbf{57.11} \\
        \quad + \ttg mask feedback to \stcfg & 72.41 & 45.50 & 55.89 \\
        \bottomrule
    \end{tabular}
\end{table}

\subsection{Analysis of Distorted Text Detection with VLM}
Our method relies on accurate identification of distorted text regions at intermediate denoising steps to apply \ttg, guiding distorted text towards high quality faithful reference. We profile the quality of distorted text detection of Qwen3-VL-8B by denoising timestep in \cref{tab:vlm_eval_summary}. Similar to \cref{sec:analysis_setup}, we generate intermediate diffusion outputs from UniT \cite{kim2025unified}, annotate them with ground truth text bounding boxes, see example in \cref{fig:vlm_input}, and ask VLM to identify which text region is hallucinated. Ground truth distorted text regions are generated by comparing OCR results of intermediate diffusion outputs from a powerful OCR model (Qwen2.5-VL-72B ~\cite{bai2025qwen2}) with GT text. As shown in \cref{tab:vlm_eval_summary}, Qwen3-VL-8B was able to maintain high quality detections throughout the denoising process with a slight drop at early steps.

{
\setlength{\tabcolsep}{0.04in}
\fontsize{9}{10}\selectfont
\aboverulesep = 0mm
\belowrulesep = 0mm %
\begin{table}[h]
\centering
\caption{VLM (Qwen3-VL-8B-Instruct) distorted-text detection results by timestep. Detection quality is stable across timesteps, with a slight improvement as the image becomes more formed.}
\label{tab:vlm_eval_summary}
\begin{adjustbox}{max width=\linewidth}
    \sisetup{
        detect-weight, %
        mode=text,
        input-symbols={}, %
        table-format=2.3, %
        text-series-to-math = true,
        propagate-math-font = true,
    }
\begin{tabular}{lrrrrrrrrrrrr}
\toprule
Dataset & \multicolumn{4}{c}{\textbf{Step 10}} & \multicolumn{4}{c}{\textbf{Step 20}}  & \multicolumn{4}{c}{\textbf{Step 40 (Final Step)}} \\
\cmidrule(lr){2-5}\cmidrule(lr){6-9}\cmidrule(lr){10-13}
 & Accuracy & Precision & Recall & F1 & Accuracy & Precision & Recall & F1 & Accuracy & Precision & Recall & F1  \\
\midrule
{\textbf{Real-Text}} & 0.67 & 0.57 & 0.66 & 0.61 & 0.68 & 0.57 & 0.66 & 0.61 & 0.70 & 0.60 & 0.67 & 0.63 \\
\textbf{SA-Text-Test} & 0.69 & 0.77 & 0.65 & 0.70 & 0.71 & 0.77 & 0.67 & 0.71 & 0.70 & 0.78 & 0.66 & 0.71 \\
\bottomrule
\end{tabular}
\end{adjustbox}
\end{table}
}

\begin{figure}%
    \centering
    \includegraphics[width=\textwidth]{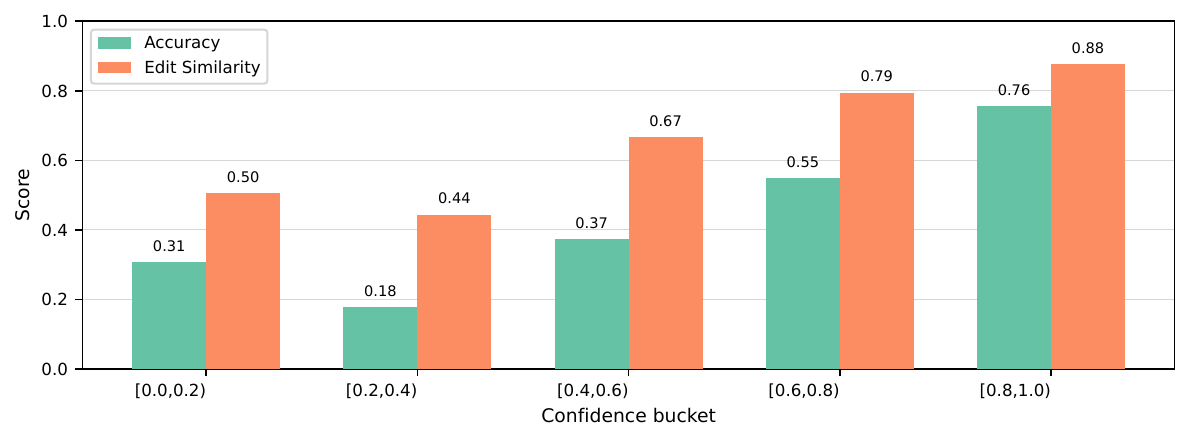}
    \caption{PaddleOCR recognition confidence correlation. Word-level recognition confidence of non-diffusion feature based word spotting system is also good proxy to word correctness, paving way for adaptation of our method on SR models without native text-awareness.}
    \label{fig:profiling_paddleocr}
\end{figure}

\rev{
\section{Dependence on External Components}
\label{sec:robustness}
\our relies on three external components: a text spotter that supplies polygons, transcriptions and confidences, a VLM that judges which regions are distorted, and a non-generative reference image that \ttg pulls flagged regions toward.
We first swap each one for weaker and stronger alternatives (\cref{sec:robust_swap}), then analyze the first two components further.
For the text spotter, we vary the degradation level, the OCR signals used and the text size on SA-Text-Test, and on Real-Text we measure each spotter on fixed inputs and bucket images by per-image spotter quality (\cref{sec:robust_spotter}).
For the judge, we replace the VLM with a threshold on TSM recognition confidence and compare against an oracle that uses GT distortion labels, both on Real-Text (\cref{sec:robust_judge}).

\subsection{Component Swaps}
\label{sec:robust_swap}
We swap each component for weaker and stronger alternatives on SA-Text-Test level 2 and report the results in \cref{tab:component_swap}; all other settings are held at their defaults.
Across all three substitutions, every \our configuration beats the UniT baseline by at least 2.44 OCR-F1, and the spread within each component is at most 1.21.
The gains do not depend on any particular external component.

\begin{table}[h]
\centering
\footnotesize
\caption{\rev{Robustness to external components on SA-Text-Test level 2. Each sub-table swaps one component while all other settings stay at their defaults; entries are OCR-F1 unless noted. Our default configuration is highlighted in \textcolor{orange}{orange}.}}
\label{tab:component_swap}
\begin{subtable}[t]{0.54\textwidth}
\centering
\caption{Text spotter}
\label{tab:swap_spotter}
\begin{adjustbox}{max width=\linewidth}
\begin{tabular}{@{}lccc@{}}
\toprule
Spotter & \stcfg only & \ttg only & \our \\
\midrule
UniT~\cite{kim2025unified} & -- & -- & 30.56 \\
\rowcolor{orange!17}TSM (UniT) & 32.92 & 31.99 & 34.09 \\
TSM (TeReDiff) & 33.00 & 32.25 & 33.67 \\
PaddleOCRv5 & 33.20 & 32.05 & 33.09 \\
\bottomrule
\end{tabular}
\end{adjustbox}
\end{subtable}
\hfill
\begin{subtable}[t]{0.40\textwidth}
\centering
\caption{VLM judge}
\label{tab:swap_vlm}
\begin{adjustbox}{max width=\linewidth}
\begin{tabular}{@{}lcc@{}}
\toprule
Judge & \ttg only & \our \\
\midrule
UniT~\cite{kim2025unified} & -- & 30.56 \\
Qwen3-VL-4B & 32.00 & 33.85 \\
\rowcolor{orange!17}Qwen3-VL-8B & 31.99 & 34.09 \\
Qwen3-VL-32B & 32.31 & 34.49 \\
\bottomrule
\end{tabular}
\end{adjustbox}
\end{subtable}

\vspace{1em}
\begin{subtable}[t]{0.54\textwidth}
\centering
\caption{Reference image source}
\label{tab:swap_ref}
\begin{adjustbox}{max width=\linewidth}
\begin{tabular}{@{}lccc@{}}
\toprule
Reference & OCR-P $\uparrow$ & OCR-R $\uparrow$ & OCR-F1 $\uparrow$ \\
\midrule
UniT~\cite{kim2025unified} & 47.08 & 22.62 & 30.56 \\
Bicubic & 52.68 & 24.03 & 33.00 \\
\rowcolor{orange!17}SwinIR & 54.09 & 24.89 & 34.09 \\
Swin2SR & 55.14 & 24.80 & 34.21 \\
\bottomrule
\end{tabular}
\end{adjustbox}
\end{subtable}
\end{table}

\paragraph{Text spotter.}
\cref{tab:swap_spotter} replaces UniT's TSM with TeReDiff's TSM~\cite{min2025tair} and with the off-the-shelf PaddleOCRv5~\cite{cui2025paddleocr}, each under \stcfg only, \ttg only, and both (\our).
Every cell improves on the UniT baseline (30.56 OCR-F1), with any of the three spotters.
UniT's TSM adopts TESTR's spotting head on diffusion features from UniT's DiT and is trained on degraded inputs, which is why it is robust on the intermediate outputs our modules consume.
PaddleOCRv5, never trained on degraded images, still substitutes for it at a cost of 1.00 OCR-F1 with \our, so our results do not depend on a degradation-specialized spotter.

\paragraph{VLM judge.}
\cref{tab:swap_vlm} varies the judge within the Qwen3-VL family~\cite{yang2025qwen3} (4B, 8B, 32B).
All three improve over the baseline by 3.29 to 3.93 OCR-F1 and differ from each other by at most 0.64, so the judge is a replaceable component rather than one the method depends on.
What \ttg contributes is the per-region verification interface and the correction toward a non-generative reference, not the particular VLM.

\paragraph{Reference image source.}
\cref{tab:swap_ref} replaces the SwinIR~\cite{liang2021swinir} reference with bicubic upsampling (weaker) and Swin2SR~\cite{conde2022swin2sr} (stronger).
Every reference improves over the baseline by 2.44 to 3.65 OCR-F1.
Swin2SR improves 0.12 points over our default SwinIR, and bicubic, which has no learned prior, still beats the baseline by 2.44.
\ttg pulls toward the reference only inside flagged regions and only as a target, so the text is still rendered by the diffusion model; a weaker reference makes a correction blurrier rather than wrong, and performance falls off slowly instead of collapsing.

\subsection{Analysis of Spotter Quality}
\label{sec:robust_spotter}
\paragraph{Spotter quality on fixed inputs.}
\cref{tab:spotter_quality} measures the three spotters, plus TESTR~\cite{Zhang_2022_CVPR}, the text evaluator used in our experiments, on inputs of various quality: the LR input, the intermediate decoded at step 10 of the 40-step UniT baseline, and the GT image.
Early intermediates resemble LR and late ones approach GT, so these three inputs span the operating range inside the denoising loop.
LR and Step 10 quantify robustness to input degradation.
We report detection H-mean at IoU 0.5 (Det-H), recognition accuracy on the module's own detections (Rec-Acc), and end-to-end OCR-F1.
Off-the-shelf TESTR is the strongest module on clean images (OCR-F1 72.9) yet collapses under degradation to last place, losing 47.3 Det-H from GT to LR, whereas UniT's TSM, trained on degraded diffusion features, loses only 4.3.
The text spotter's training distribution thus determines robustness to the degraded inputs our modules operate on.
PaddleOCR has lower performance on the LR and denoising intermediates, as one would expect: it is a worse detector overall, but among the detections it does produce it is relatively capable in terms of recognition, \ie, it mostly detects things it can later recognize.
However, it remains inferior to the diffusion TSMs on degraded images in both detection and recognition.
Our intention with PaddleOCR is to show that our added modules are not bound to a specific spotter: despite it being a fairly weak spotter on degraded text, using PaddleOCR with \our still improves OCR-F1 by 2.53 points over the baseline model (33.09 vs.\ 30.56, \cref{tab:swap_spotter}).
In other words, our method is still beneficial even with a non-degradation-specialized, off-the-shelf spotter.
PaddleOCR's confidence also remains well correlated with correctness on our pipeline's inputs (\cref{fig:profiling_paddleocr}).

\begin{table}[t]
\centering
\footnotesize
\caption{\rev{Spotter quality on fixed inputs (Real-Text). Each module runs at its default inference settings on the LR input, the step-10 intermediate of the UniT baseline, and the GT image. Det-H is detection H-mean at IoU 0.5, Rec-Acc is recognition accuracy on the module's own true-positive detections, OCR-F1 is end-to-end. TESTR is the evaluator used for all OCR metrics in the paper.}}
\label{tab:spotter_quality}
\begin{tabular}{@{}lccc@{\hspace{1.2em}}ccc@{\hspace{1.2em}}ccc@{}}
\toprule
& \multicolumn{3}{c}{LR} & \multicolumn{3}{c}{Step 10} & \multicolumn{3}{c}{GT} \\
\cmidrule(lr){2-4} \cmidrule(lr){5-7} \cmidrule(lr){8-10}
OCR module & Det-H & Rec-Acc & OCR-F1 & Det-H & Rec-Acc & OCR-F1 & Det-H & Rec-Acc & OCR-F1 \\
\midrule
TSM (TeReDiff) & 61.1 & 69.5 & 42.5 & 76.0 & 78.2 & 59.4 & 89.3 & 75.5 & 67.4 \\
\rowcolor{orange!17}TSM (UniT) & 68.8 & 72.8 & 50.1 & 74.8 & 76.7 & 57.3 & 73.1 & 76.0 & 55.5 \\
PaddleOCRv5 & 49.1 & 86.2 & 42.3 & 54.2 & 85.3 & 46.2 & 65.4 & 92.0 & 60.2 \\
TESTR~\cite{Zhang_2022_CVPR} & 37.5 & 80.8 & 30.3 & 69.4 & 78.9 & 54.8 & 84.8 & 86.0 & 72.9 \\
\bottomrule
\end{tabular}
\end{table}

\paragraph{Degradation level.}
\cref{tab:spotter_degradation} reports \our with each spotter under increasing degradation.
All models decline as degradation increases, but the TSM-enhanced versions remain significantly more robust than the baseline as they are trained on degraded images.
Specifically, TSM (TeReDiff) excels on the test set with minor degradations, while TSM (UniT) proves more resilient under more severe degradations (levels 2 and 3).
This is also supported by \cref{tab:spotter_quality}.

\paragraph{OCR signals.}
\cref{tab:signal_ladder} adds one OCR signal per row on SA-Text-Test level 2; the image-only judge sees the annotated image with index markers but no transcriptions.
The integration of OCR signals consistently improves performance over the UniT baseline, with even the most basic configuration (TB CFG, detection boxes only) yielding a measurable increase in OCR-F1 ($+1.86$).

\begin{table}[t]
\centering
\footnotesize
\caption{\rev{Text spotter under varying degradation and OCR signals, OCR-F1 on SA-Text-Test. (a) \our with each spotter at degradation levels 1 to 3. (b) One OCR signal added per row on SA-Text-Test level 2.}}
\label{tab:spotter_signals}
\begin{subtable}{\linewidth}
\centering
\caption{\rev{Degradation level}}
\label{tab:spotter_degradation}
\begin{tabular}{@{}lccc@{}}
\toprule
Spotter (\our) & L1 & L2 & L3 \\
\midrule
UniT~\cite{kim2025unified} & 32.79 & 30.56 & 22.85 \\
\rowcolor{orange!17}TSM (UniT) & 37.06 & 34.09 & 25.36 \\
TSM (TeReDiff) & 37.75 & 33.67 & 25.09 \\
PaddleOCRv5 & 36.74 & 33.09 & 24.79 \\
\bottomrule
\end{tabular}
\end{subtable}
\par\medskip
\begin{subtable}{\linewidth}
\centering
\caption{\rev{OCR signals}}
\label{tab:signal_ladder}
\begin{tabular}{@{}llc@{}}
\toprule
Configuration & OCR signal added & OCR-F1 \\
\midrule
UniT~\cite{kim2025unified} & -- & 30.56 \\
TB CFG & boxes in CFG & 32.42 \\
\quad + \ttg, image-only judge & boxes in judge & 33.04 \\
\quad + \ttg, full judge & transcriptions in judge & 33.59 \\
\rowcolor{orange!17}\stcfg + \ttg & confidence in CFG & 34.09 \\
\bottomrule
\end{tabular}
\end{subtable}
\end{table}

\paragraph{Text size.}
Small text is where spotters are weakest.
\cref{tab:text_size} reports \our on SA-Text-Test level 2 by text size.
Each GT text instance is binned by its polygon area, with bin edges set at the 25th, 50th, and 75th percentiles of that dataset's own area distribution, so $<$p25 holds the smallest quarter of text instances and $>$p75 the largest.
Performance varies significantly by text size.
We considerably improve OCR-F1 over the baseline in all cases when $>$p25.
For $<$p25 (under 695\,px$^2$, approximately $26\times26$\,px), all models perform similarly, as the text is too small to recover regardless of the spotter used.

\paragraph{Per-image spotter quality.}
\cref{tab:spotter_buckets} buckets the Real-Text test images by per-image spotter (TSM (UniT)) quality, using Det-H on LR, and compares \our with the baseline within each bucket.
Our approach improves final text quality across all buckets of detector performance.
On the 295 images where the spotter fails completely on LR images, our interventions are only sparsely triggered, so the result is similar to the baseline; the $+1.27$ difference has a bootstrap 95\% confidence interval that includes zero, as does the $+3.86$ on the 38 poor-detection images.
As the spotter improves in detection performance, our improvements are more pronounced (from $+2.92$ to $+5.39$).
Our modules' benefits are therefore only weakly dependent on spotter performance, and even when the TSM fails badly, the result does not fall below the baseline.

\begin{table}[t]
\centering
\footnotesize
\caption{\rev{Break down of OCR-F1 gains by text size and per-image spotter quality. (a) GT text instances binned by polygon area into SA-Text-Test level 2 quartiles; the lowest bin covers areas under about 695\,px$^2$. (b) Real-Text images grouped by the detection H-mean of UniT's TSM on the LR input, evaluated on baseline vs.\ \our within each group.}}
\label{tab:spotter_breakdown}
\begin{subtable}{\linewidth}
\centering
\caption{\rev{Text size}}
\label{tab:text_size}
\begin{adjustbox}{max width=\linewidth}
\begin{tabular}{@{}lcccc@{}}
\toprule
Spotter (\our) & $<$p25 & p25--p50 & p50--p75 & $>$p75 \\
\midrule
UniT~\cite{kim2025unified} & 3.18 & 6.97 & 32.67 & 57.79 \\
\rowcolor{orange!17}TSM (UniT) & 3.25 & 9.68 & 37.88 & 60.90 \\
TSM (TeReDiff) & 3.23 & 10.18 & 35.62 & 61.34 \\
PaddleOCRv5 & 2.88 & 10.43 & 36.68 & 59.57 \\
\bottomrule
\end{tabular}
\end{adjustbox}
\end{subtable}
\par\medskip
\begin{subtable}{\linewidth}
\centering
\caption{\rev{Per-image spotter quality}}
\label{tab:spotter_buckets}
\begin{adjustbox}{max width=\linewidth}
\begin{tabular}{@{}lrccc@{}}
\toprule
Spotter Det-H on LR & \# img & UniT & \our & $\Delta$ \\
\midrule
$= 0$ & 295 & 18.32 & 19.58 & $+1.27$ \\
$(0, 0.5]$ & 38 & 31.17 & 35.03 & $+3.86$ \\
$(0.5, 1)$ & 133 & 57.26 & 62.64 & $+5.39$ \\
$= 1$ & 381 & 75.84 & 78.76 & $+2.92$ \\
\midrule
All & 847 & 53.74 & 57.11 & $+3.38$ \\
\bottomrule
\end{tabular}
\end{adjustbox}
\end{subtable}
\end{table}

\subsection{Mask Prediction in \ttg}
\label{sec:robust_judge}
\rev{\paragraph{TSM-confidence judge.}
As a VLM-free alternative, we flag text regions whose TSM recognition confidence $c_j$ falls below a cutoff $c_\text{cutoff}$.
\cref{tab:judge_alt} sweeps $c_\text{cutoff} \in \{0.4, 0.5, 0.6, 0.7\}$, with the mask recomputed at every step ($K{=}1$) for every judge in the table; the best cutoff ($c_\text{cutoff}{=}0.6$) reaches 57.04 OCR-F1 on Real-Text, 0.52 below the VLM judge.
This threshold judge is the VLM-free configuration of \our, as it removes every VLM call from the denoising loop.
However, it is important to note that TSM confidence is a weaker signal for hallucination: a confidently wrong prediction yields high confidence on distorted text, while a correct but ambiguous character yields low confidence on clean text.
The cutoff is also spotter-specific, %
so a cutoff tuned on one spotter does not generalize to another, whereas the VLM judge runs unchanged over all three spotters in \cref{tab:swap_spotter} and needs no tuned cutoff.
Finally, the TSM recognizer decodes only unaccented Latin letters and cannot score text in other scripts, whereas Qwen3-VL can also judge characters from more languages.}

\begin{table}[h]
\centering
\footnotesize
\caption{\rev{Judge alternatives on Real-Text, with the mask recomputed at every step ($K{=}1$) for every judge. The TSM-confidence judge flags regions whose recognition confidence falls below $c_\text{cutoff}$; the oracle guides the regions that come out wrong with \ttg off, with the correction held fixed. Our judge is highlighted in \textcolor{orange}{orange}.}}
\label{tab:judge_alt}
\begin{tabular}{@{}lccc@{}}
\toprule
Judge & OCR-P & OCR-R & OCR-F1 \\
\midrule
\rev{TSM-conf., $c_\text{cutoff}{=}0.4$} & \rev{73.47} & \rev{46.53} & \rev{56.97} \\
\rev{TSM-conf., $c_\text{cutoff}{=}0.5$} & \rev{73.16} & \rev{46.53} & \rev{56.88} \\
\rev{TSM-conf., $c_\text{cutoff}{=}0.6$} & \rev{73.03} & \rev{46.80} & \rev{57.04} \\
\rev{TSM-conf., $c_\text{cutoff}{=}0.7$} & \rev{73.00} & \rev{46.74} & \rev{56.99} \\
\midrule
\rowcolor{orange!17}Qwen3-VL-8B (\our) & \rev{73.70} & \rev{47.23} & \rev{57.56} \\
Oracle (GT distortion labels) & 75.08 & 49.81 & 59.89 \\
\bottomrule
\end{tabular}
\end{table}

\paragraph{Oracle judge.}
To quantify what the judge's imperfection costs on text, we compare against an oracle judge using GT distortion labels (\cref{tab:judge_alt}).
We first run the pipeline with \ttg off and score its output, which tells us exactly which text regions come out wrong; a second run then guides precisely those regions, holding the correction mechanism fixed.
The VLM judge is \rev{2.33} OCR-F1 below the oracle on Real-Text (\rev{57.56} vs.\ 59.89), and it is superior to the OCR-confidence baseline.
Judge errors are asymmetric: a false positive costs sharpness, not factuality, and a false negative is a no-op, which is why OCR-P rises despite imperfect detection (\cref{tab:real-text-main,tab:syn-text-main-lv2}); background quality is unaffected since corrections are masked to text polygons (\cref{tab:background-iqa}).

}

\section{VLM Prompt Design for \ttg}
\label{app:vlm_prompt}

\begin{figure}[htbp]
    \centering
    \includegraphics[width=0.72\textwidth]{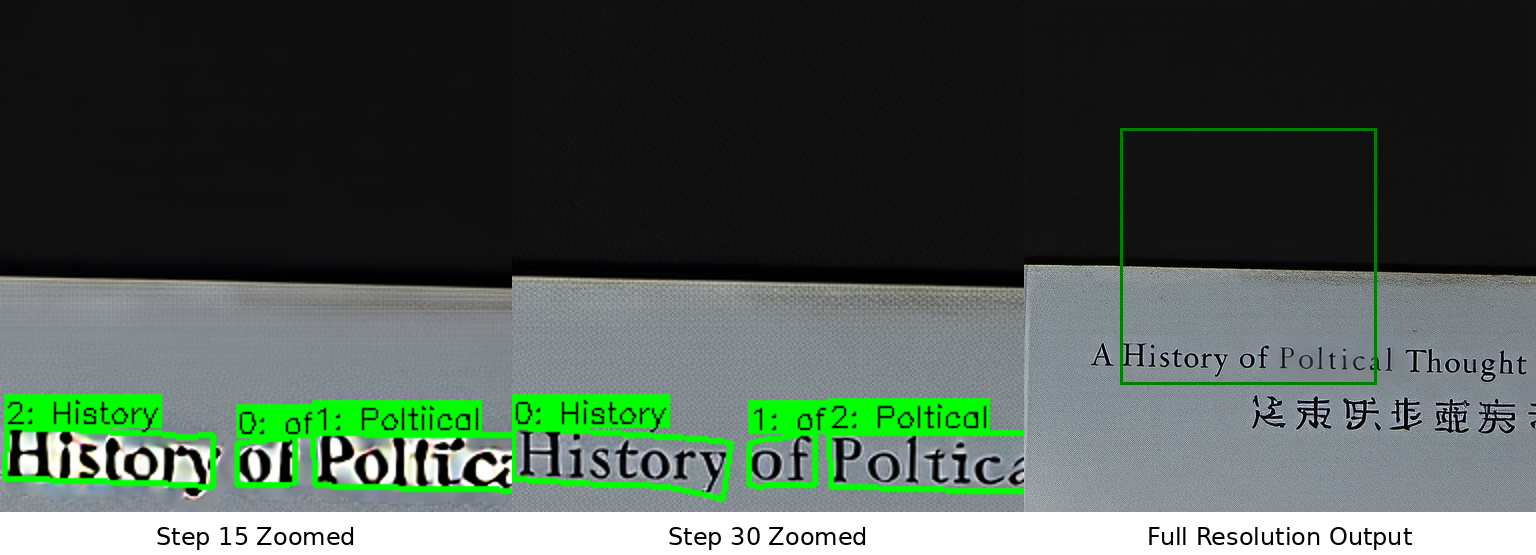}
    \caption{Example annotated inputs to the VLM. Left and centre: up-sampled centre crops of step-15 and step-30 intermediate denoised outputs. Right: full-resolution final output. Green polygons with integer labels mark TSM-detected text regions.}
    \label{fig:vlm_input}
\end{figure}

We explored several prompting methods for distorted text region detection using VLM. The VLM receives an annotated intermediate denoised image in which each text region detected by the text spotting module (TSM) is outlined with a green polygon and labeled with an integer index. \cref{fig:vlm_input} shows example annotated inputs. Together with the image, we pass a text prompt that describes the task, provides a \emph{region list} pairing each index with its TSM-recognized word (\eg \texttt{0: "hello", 1: "world", \ldots}), and requests a comma-separated list of distorted region indices (or \texttt{NONE}).

We compare three prompt variants \rev{(\cref{fig:vlm_prompts})} that differ in the input images provided and the specificity of the distortion criteria\rev{; the wording that differs from Prompt-default is marked in orange}. \textbf{Prompt-default} (our default, \cref{fig:prompt_v0_no_lq}) passes only the intermediate restored image and asks the VLM to check whether each region's text is clearly formed, legible, and correctly spelled, flagging regions that appear distorted, hallucinated, misspelled, or incorrectly rendered.
\textbf{Prompt-LR} (\cref{fig:prompt_v0_lq}) uses the same wording and criteria as \textbf{Prompt-default}, but additionally provides the low-resolution (LR) input image so the VLM can compare the restored text directly against the original degraded version. The LR input image has been upsampled to the same resolution as the restored image, and also has the same text and polygon overlay shown in \cref{fig:vlm_input}.
\textbf{Prompt-concise} (\cref{fig:prompt_v2_no_lq}) uses only the restored image but collapses the multi-criterion assessment to a single question of whether the text \emph{looks hallucinated}, omitting the legibility and spelling criteria.

\cref{tab:vlm_prompt_ablation} reports OCR metrics for each variant. 
\textbf{Prompt-default} attains the highest OCR recall (47.01) and F1 (57.11), and is our default.
\textbf{Prompt-concise} achieves slightly higher OCR precision (73.45) but lower OCR recall (46.63), yielding a slightly lower OCR-F1 (57.05).
The simplicity of the prompt likely causes the VLM to flag more instances, due to the lack of concrete definition of what constitutes a hallucinated text instance. 
\textbf{Prompt-LR} achieves the lowest OCR performance despite the additional LR context.
We hypothesize that seeing the degraded LR input increases the complexity of the VLM's task. Instead of judging a single image in isolation, the model must process two images simultaneously and cross-reference them to assess quality in the second, which appears to introduce noise in both directions: some genuinely distorted regions are missed and some clean regions are incorrectly flagged.
The result is that the LR image, rather than acting as a useful reference, degrades the overall reliability of the VLM's distortion signal.

\begin{figure}[htbp]
\centering
\begin{subfigure}{\textwidth}
\begin{lstlisting}[basicstyle=\scriptsize\ttfamily, breaklines=true, columns=fullflexible, keepspaces=true, frame=single, rulecolor=\color{black}, xleftmargin=4pt, xrightmargin=4pt, aboveskip=2pt, belowskip=2pt, moredelim={**[is][\color{orange!85!black}]{@@}{@@}}]
You are given an image with labeled text regions. Each region is outlined with a green polygon and labeled with its index number.
The labeled regions are: 0: "hello", 1: "world", ...
For each region, examine whether the text appears clearly formed, legible, and correctly spelled. Identify regions where the text looks distorted, hallucinated, misspelled, or incorrectly rendered.
Output ONLY a comma-separated list of the index numbers of distorted regions. If all regions look correct, output NONE.
\end{lstlisting}
\caption{\textbf{Prompt-default} (single-image, descriptive). The VLM assesses the restored image alone, checking legibility, spelling, and hallucination across all detected regions.}
\label{fig:prompt_v0_no_lq}
\end{subfigure}
\par\vspace{6pt}
\begin{subfigure}{\textwidth}
\begin{lstlisting}[basicstyle=\scriptsize\ttfamily, breaklines=true, columns=fullflexible, keepspaces=true, frame=single, rulecolor=\color{black}, xleftmargin=4pt, xrightmargin=4pt, aboveskip=2pt, belowskip=2pt, moredelim={**[is][\color{orange!85!black}]{@@}{@@}}]
You are given @@two images@@ with labeled text regions@@: the first is the low-quality input, the second is the restored version@@. @@Each image has labeled text regions outlined@@ with a green polygon and labeled with its index number.
The labeled regions are: 0: "hello", 1: "world", ...
For each region, examine whether the text @@in the restored (second) image@@ appears clearly formed, legible, and correctly spelled. Identify regions where the text looks distorted, hallucinated, misspelled, or incorrectly rendered.
Output ONLY a comma-separated list of index numbers of @@hallucinated regions. If none are hallucinated, output NONE.@@
\end{lstlisting}
\caption{\textbf{Prompt-LR} (dual-image). The VLM receives the low-resolution (LR) image first and the restored image second, applying the same broad quality criteria as Prompt-default.}
\label{fig:prompt_v0_lq}
\end{subfigure}
\par\vspace{6pt}
\begin{subfigure}{\textwidth}
\begin{lstlisting}[basicstyle=\scriptsize\ttfamily, breaklines=true, columns=fullflexible, keepspaces=true, frame=single, rulecolor=\color{black}, xleftmargin=4pt, xrightmargin=4pt, aboveskip=2pt, belowskip=2pt, moredelim={**[is][\color{orange!85!black}]{@@}{@@}}]
You are given an image with labeled text regions. Each region is outlined with a green polygon and labeled with its index number.
The labeled regions are: 0: "hello", 1: "world", ...
For each region, examine whether the text @@in the image looks hallucinated.@@
Output ONLY a comma-separated list of index numbers of @@hallucinated regions. If none are hallucinated, output NONE.@@
\end{lstlisting}
\caption{\textbf{Prompt-concise} (single-image, simple). A minimal prompt that asks only whether text looks hallucinated, without additional legibility or spelling criteria.}
\label{fig:prompt_v2_no_lq}
\end{subfigure}
\caption{\rev{VLM prompt variants. \textcolor{orange!85!black}{Orange} marks the wording that differs from Prompt-default.}}
\label{fig:vlm_prompts}
\end{figure}

\begin{table}[h]
    \centering
    \caption{Ablation on VLM prompt variants. OCR metrics on the Real-Text benchmark; all other settings are held fixed. \rev{Our} default prompt is highlighted in \textcolor{orange}{orange}.}
    \label{tab:vlm_prompt_ablation}
    \begin{tabular}{@{}lccc@{}}
        \toprule
        Prompt Variant  & {OCR-P $\uparrow$} & {OCR-R $\uparrow$ }& {OCR-F1 $\uparrow$ } \\
        \midrule
        \rowcolor{orange!17}Prompt-default (single-image, descriptive)  & 72.75 & 47.01 & 57.11 \\
        Prompt-LR (dual-image, descriptive) & 72.36 & 46.53 & 56.64 \\
        Prompt-concise (single-image, simple)       & 73.45 & 46.63 & 57.05 \\
        \bottomrule
    \end{tabular}
\end{table}

\section{Additional Qualitative Examples}
\label{app:qualitative}

\begin{figure}[t]
    \centering
    \includegraphics[page=1, width=\textwidth]{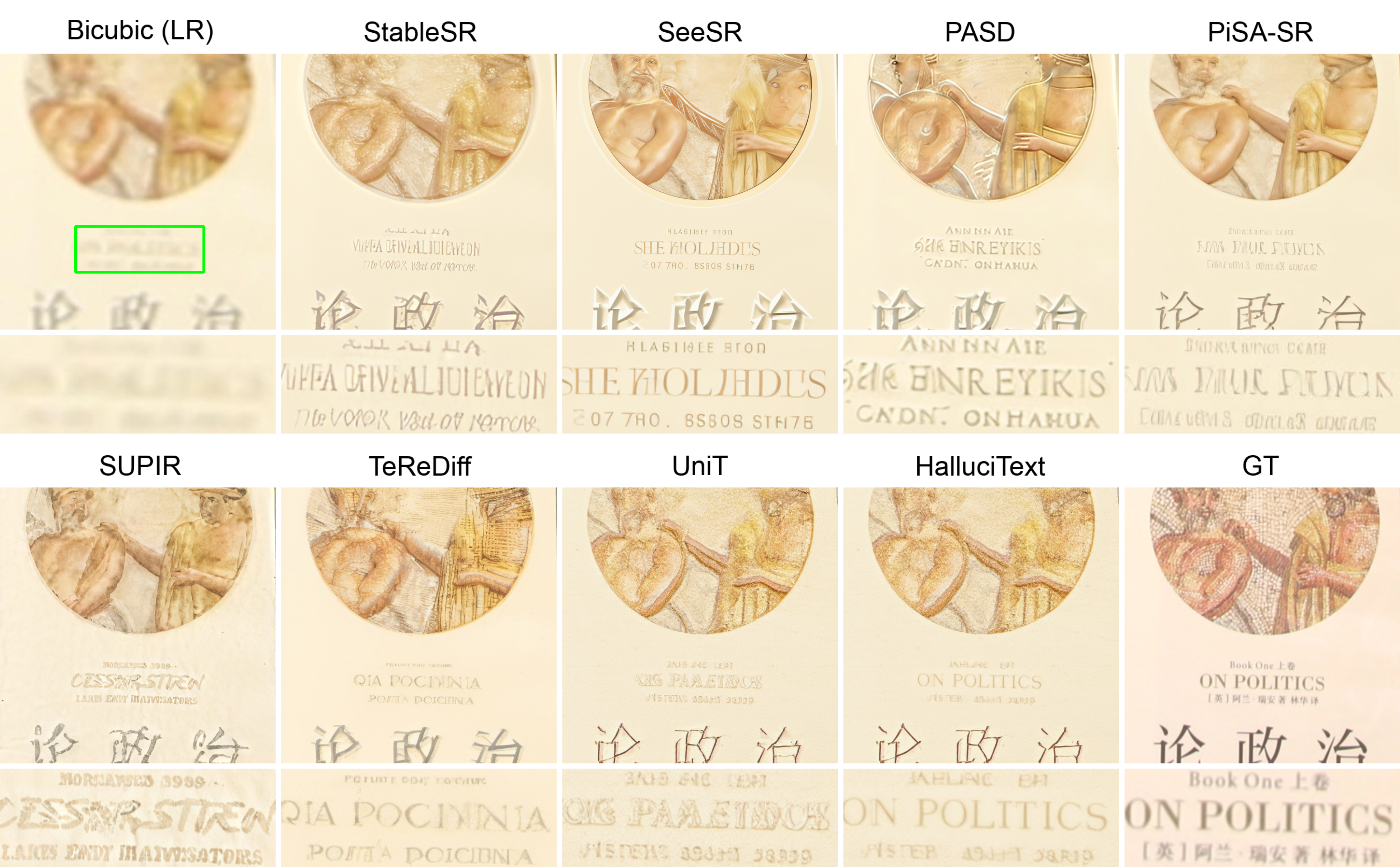}
    \vfill
    \includegraphics[page=2, width=\textwidth]{figures/supp-qualitative-font.pdf}
    \caption{Qualitative comparison between our \our and baselines in recovering fonts of different styles and sizes.
    }
    \label{fig:supp-qual-1-font}
\end{figure}

\begin{figure}[t]
    \centering
    \includegraphics[page=1, width=\textwidth]{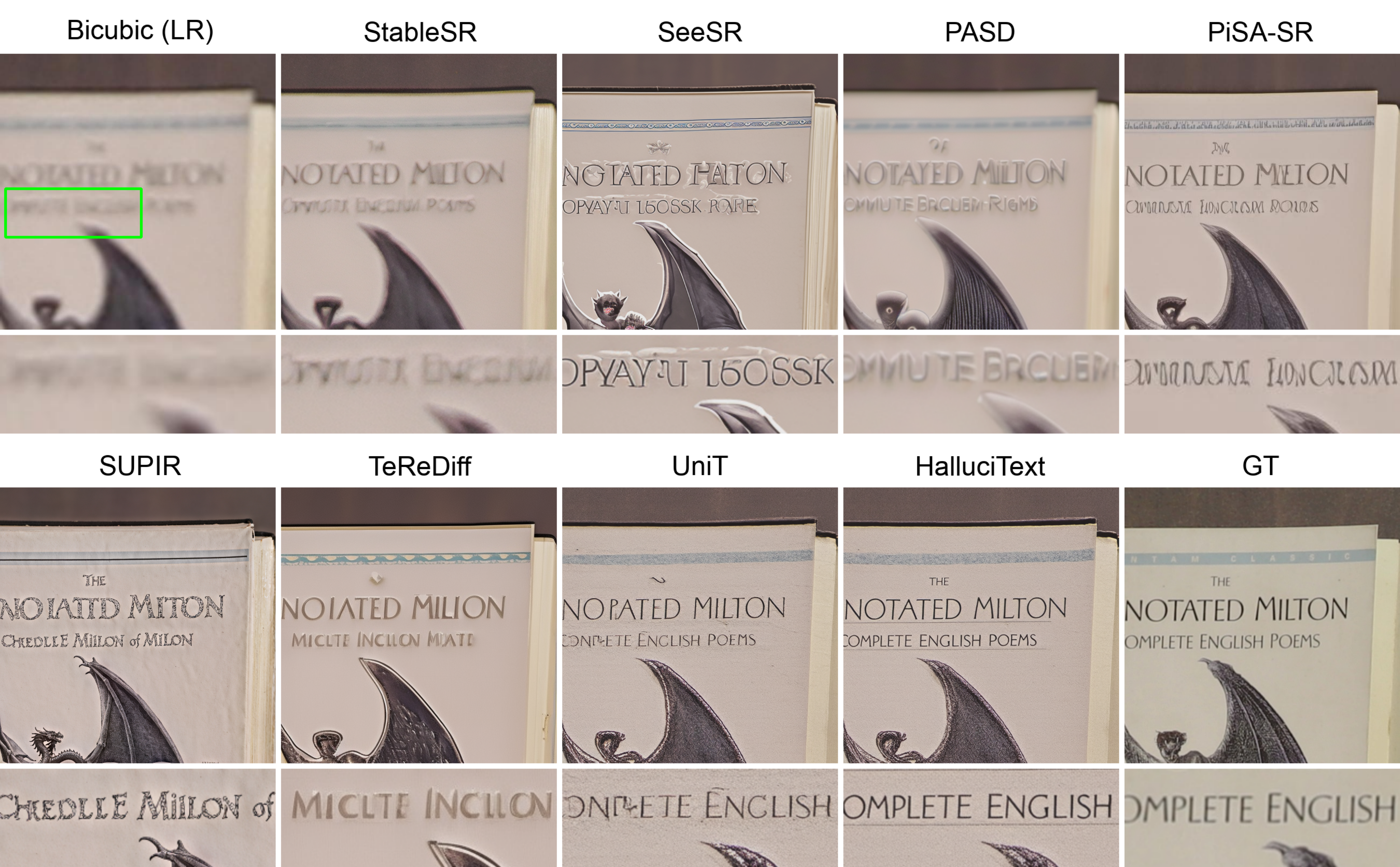}
    \vfill
    \includegraphics[page=2, width=\textwidth]{figures/supp-qualitative-cwcfg.pdf}
    \caption{Qualitative examples where \stcfg guides our \our correctly recover texts. Notice text-aware baselines (TeReDiff \cite{min2025tair}, UniT~\cite{kim2025unified}) likely recognized but was not able to perfectly render some of the texts.
    }
    \label{fig:supp-qual-1-cwcfg}
\end{figure}

\begin{figure}[t]
    \centering
    \includegraphics[page=1, width=\textwidth]{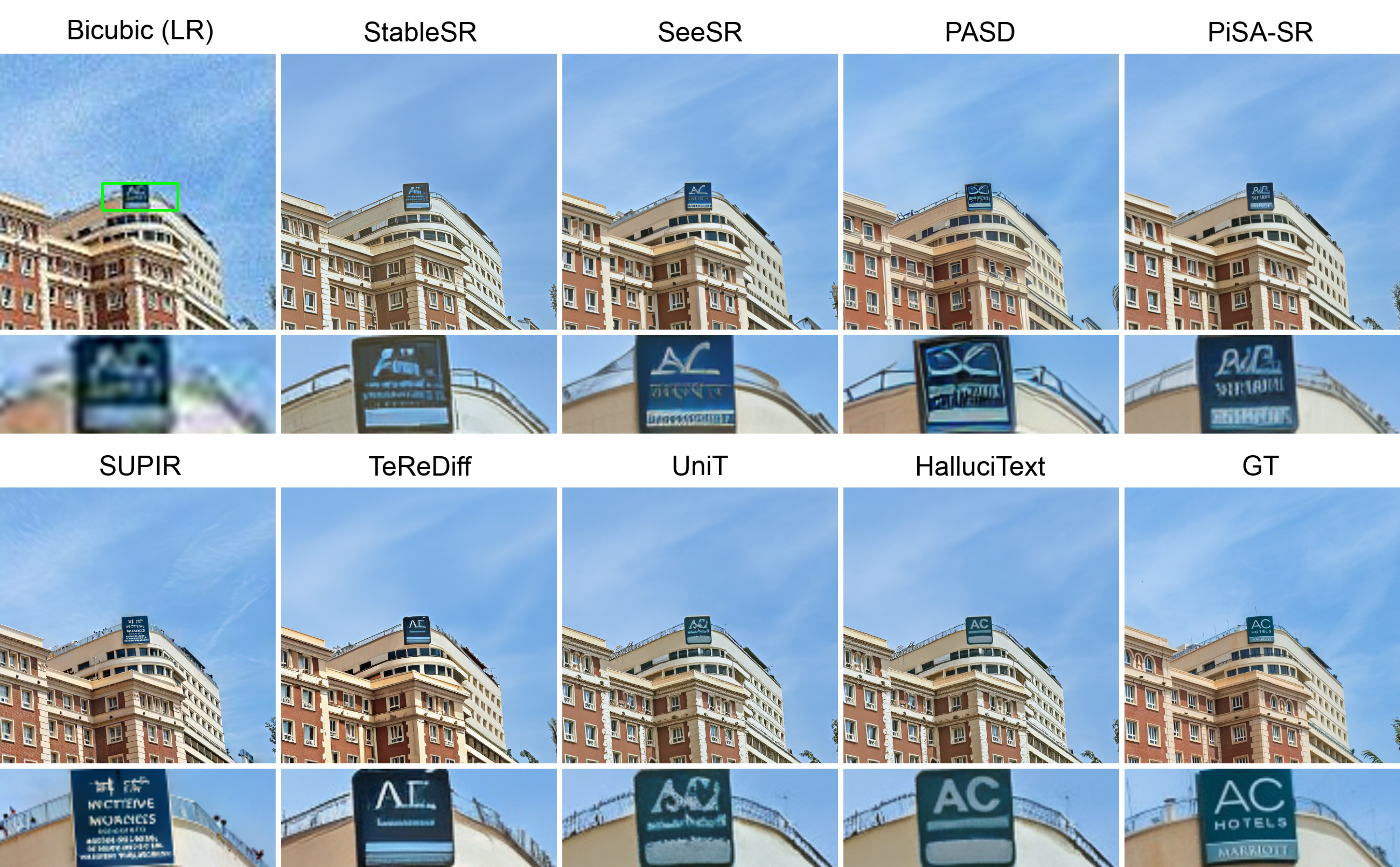}
    \vfill
    \includegraphics[page=2, width=\textwidth]{figures/supp-qualitative-vttg.pdf}
    \caption{Qualitative examples our \our regresses to faithful restoration with \ttg where text evidence is weak, without compromising details in background regions.
    }
    \label{fig:supp-qual-1-vttg}
\end{figure}

\begin{figure}[t]
    \centering
    \includegraphics[page=1, width=\textwidth]{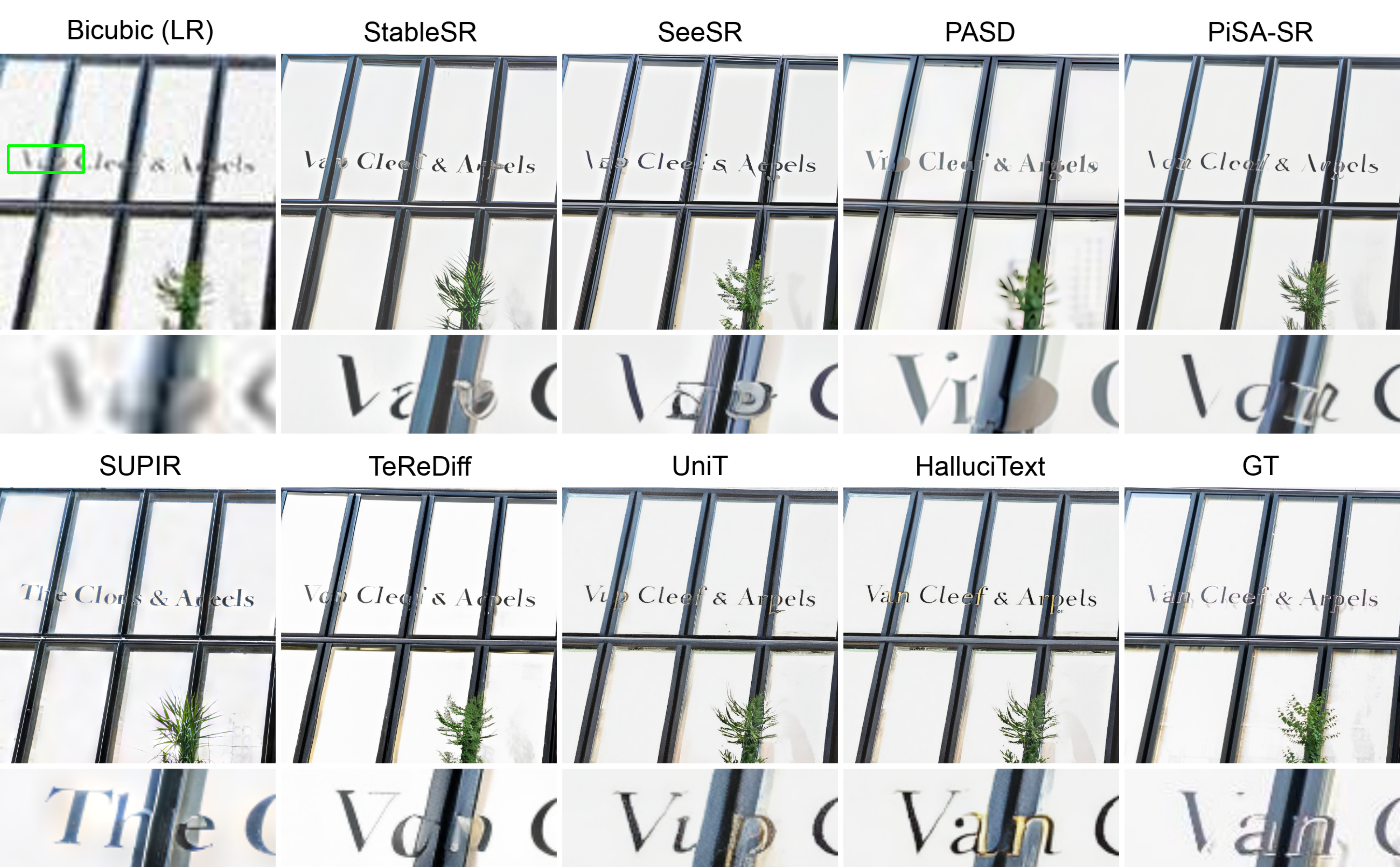}
    \vfill
    \includegraphics[page=2, width=\textwidth]{figures/supp-qualitative-failure.pdf}
    \caption{Some cases where our \our missed similar fonts or characters.
    }
    \label{fig:supp-qual-1-failure}
\end{figure}

In this section, we include additional qualitative comparisons. \cref{fig:supp-qual-1-font} showcases our method's ability to recover texts of different font sizes and styles. \cref{fig:supp-qual-1-cwcfg} includes examples where \stcfg greatly enhances text regions quality, while \cref{fig:supp-qual-1-vttg} showcases where \ttg regresses text regions with very weak evidence to slightly blurry but faithful restorations. We also show some failure cases in \cref{fig:supp-qual-1-failure}.

\end{document}